\documentclass[pdflatex,sn-apa]{sn-jnl}
\usepackage[T1]{fontenc}
\usepackage[utf8]{inputenc}
\usepackage{lmodern,microtype,textcomp}
\usepackage{xcolor}
\usepackage{amsmath,amssymb,bm}
\usepackage{graphicx,booktabs,tabularx,array,longtable}
\usepackage{enumitem}
\usepackage[section]{placeins}
\usepackage{xurl}
\RenewDocumentEnvironment{APACrefURL}{O{} +b}{\expandafter\url#2}{}
\hypersetup{bookmarksdepth=3,pdftitle={CoDiet: What went wrong? A methodological retrospective},pdfauthor={Vyacheslav Kungurtsev},colorlinks=true,linkcolor=blue!45!black,citecolor=blue!45!black,urlcolor=blue!45!black}
\setlist{itemsep=3pt,topsep=5pt,leftmargin=*}
\newcolumntype{L}[1]{>{\raggedright\arraybackslash}p{#1}}
\newcommand{\E}{\mathbb E}

\newcommand{\Pa}{\operatorname{pa}}
\newcommand{\doop}{\operatorname{do}}
\newcommand{\Var}{\operatorname{Var}}
\newcommand{\Cov}{\operatorname{Cov}}
\newcommand{\rank}{\operatorname{rank}}

\newcommand{\EUR}[1]{\texteuro#1}
\begin{document}
\title[CoDiet: What went wrong?]{CoDiet: What went wrong? A methodological retrospective}
\author*[1]{\fnm{Vyacheslav} \sur{Kungurtsev}}\email{kunguvya@fel.cvut.cz}
\affil[1]{\orgdiv{Department of Computer Science, Faculty of Electrical Engineering}, \orgname{Czech Technical University in Prague}, \orgaddress{\street{Karlovo n{\'a}m{\v e}st{\'i} 13}, \city{Prague}, \postcode{121 35}, \country{Czech Republic}}}
\abstract{CoDiet undertook to develop causal models from its initial study and use them to guide personalised nutrition. A search through 28 December 2026 found no paper identifying the effect of a specified dietary change on a biological or disease endpoint from the observational pilot. The project’s own reports explain the failure. The investigators fitted graphical models to 16 sleep, activity and food-recall variables in 30 five-day records from fewer than 30 people. They interpreted an arrow from sleep efficiency to sleep duration as causal, although duration enters the definition of efficiency. The team developing recommendations deferred reinforcement learning and used an external cohort for prediction. I reconstruct these decisions and ask which ones a competent research design would have ruled out in advance. Dense graph experiments, elementary rank arguments and observationally equivalent response models show why exact optimisation could not settle the scientific question. I develop a narrower programme of dietary contrasts, calibrated exposure histories, Bayesian model averaging and targeted experimentation. Horizon Europe should require a worked identification argument for each major causal claim and record explicitly when a project changes its scientific objective.}
\maketitle
\noindent{\small\href{https://orcid.org/0000-0003-2229-8824}{ORCID 0000-0003-2229-8824}\hfill Evidence cutoff 28 December 2026\par}

\section{What CoDiet undertook to learn}\label{sec:intro}

Consider one elementary question for a personalised nutrition system. A participant habitually eats a particular breakfast. What change in a specified blood marker should that person expect if, over the next seven weeks, a fixed portion of one food is replaced by an equal-energy portion of another? A credible answer requires the two menus, the population to which the answer applies, a response measured at an appropriate time and a reason to believe that the estimated difference would follow from changing the menu. CoDiet assembled an unusually rich collection of measurements. Its causal-learning programme failed to supply a public answer even at the level of a population contrast of this kind.

\subsection{The commitment and the test of success}

CoDiet is a Horizon Europe project on diet-related non-communicable diseases (NCDs). Its overarching objective includes “a tool that will assess dietary-induced NCD risk”~\citep{codiet_cordis}. The European Commission records an EU contribution of \EUR{7{,}330{,}589.25} for the whole project, running from 1 January 2023 to 30 June 2027. I examine the connection between the observational pilot in work package 2 (WP2) and the proposed recommendation system. Work package 3 (WP3) addressed data structure and causal discovery. WP4 was entitled \emph{Causally-Informed Machine Learning Models and Personalized Intervention Recommendation}. Its Task 4.2 concerned forecasting with causal models~\citep[p.~1]{codiet_d42}.

The commitment is unusually explicit. In deliverable D4.1 the authors write, “we strive to develop (WP3) and use (WP4) causal models, from the initial study onwards”~\citep[p.~12]{d41}. D4.2 describes the aim as “to perform the eventual causal learning” and proposes using inference in a dynamic Bayesian network (DBN) to compute the reward for a reinforcement learning (RL) platform~\citep[pp.~4, 6]{codiet_d42}. D3.2 had already motivated the programme by the need to quantify causal relations from measurements~\citep[pp.~3--4]{codiet_d32}. The empirical question is whether the methods produced knowledge of how intervening on diet would change health.

I use a deliberately modest criterion. A paper qualifies if it uses participants from the observational pilot, specifies a dietary change and comparator, estimates an effect on a biological or disease outcome, and explains which observations and assumptions identify that effect. An effect is identified if every model consistent with the stated assumptions and the observable distribution gives the same answer. A null estimate or a wide interval qualifies. So does an average effect without any claim to individualisation. An explicit demonstration that a proposed effect is unidentified would also be an important scientific result and a reason to redesign the study. This criterion is my assessment of the scientific promise. The Commission’s shorter description of D3.4 asks for initial methods and open-source software. It is possible to supply both while leaving the scientific question open~\citep{cordisresults}.

\subsection{What the public record contains}

I screened the Commission's catalogue for grant 101084642 and searched Europe PMC, OpenAlex and Crossref for records dated from 1 January 2023 through 28 December 2026. Table~\ref{tab:search} gives the search scope. The accompanying archive records the queries, returned titles, identifiers where available and the reason for excluding apparent matches. I checked the project's publication and repository pages, protocols, public deliverables and additional publications found through targeted searches. The screen used titles followed by abstracts or available methods for plausible matches. It covered public evidence and cannot inventory private analyses or unindexed work.

\begin{table}[tb]
\caption{Publication search at the evidence cutoff. The sources overlap. The last column counts records satisfying the pilot-effect criterion within each source.}
\label{tab:search}
\centering\small
\begin{tabularx}{\linewidth}{@{}L{2.6cm}Xrr@{}}
\toprule
Source & Selection & Records & Eligible\\
\midrule
CORDIS & Grant 101084642. The catalogue classified 19 records as proceedings, seven as peer-reviewed articles and two as other publications. & 28 & 0\\
Europe PMC & Any of CoDiet, 101084642 or ISRCTN11564218. & 28 & 0\\
OpenAlex & Works search for CoDiet. & 79 & 0\\
Crossref & Title search for CoDiet. & 9 & 0\\
\bottomrule
\end{tabularx}
\end{table}

\textbf{I found no paper or preprint meeting the criterion.} That finding matters because substantial work has already appeared on both sides of the missing inference. The following chronology establishes what the project attempted, what data it used and what it achieved.

\paragraph{From prototypes to participant data.}
D3.2, dated December 2023, described a causal-discovery prototype. In June 2024 D3.3 specified the cohort size, sampling schedule and molecular assays. D4.2 records its first submission in June and a revision in October 2024. It presented the exact graph learners ExDAG and ExDBN as conference submissions alongside work on Bayesian inference and benchmarking~\citep[pp.~3--4]{codiet_d42}. ExDAG first appeared publicly in June 2024 and ExDBN in October. The later 2025 versions supply the larger computational results discussed below~\citep{rytir2024exdag,rytir2024exdbn}.

D3.4 made the link to recommendations explicit. Its executive summary describes more realistic causal models as a “fundamental component” of the intended recommender and identifies regular, complete observations and the absence of confounding as idealisations of the preceding work~\citep[p.~4]{d34}. Its December 2024 example fitted ExDBN and a mixed-graph method, ExMAG, to actual CoDiet records from Imperial College London. The example concerned sleep, activity and self-reported nutrients. The authors gave several arrows a causal interpretation~\citep[pp.~5--8]{d34}. Section~\ref{sec:exact} examines the strongest examples on their merits. None supplies an intervention contrast for the pilot's multi-omics responses.

\paragraph{From unavailable data to a different problem.}
D4.3, also dated December 2024, explicitly states that most required components of the WP2 dataset were unavailable to that task. The investigators turned to NutriTech, an external study with 30 subjects providing relevant dietary information and one broadly similar intervention. They analysed prediction and coordinated changes in biomarkers. The report explains why the available data precluded the intended RL analysis at that stage~\citep[pp.~4--6, 22--23]{d43}. Predicting an outcome under a common regimen leaves open how that outcome would differ under an alternative. The change of dataset was understandable. The scientific question had changed with it.

\paragraph{What the subsequent studies measured.}
The second periodic report describes associations between diet, multi-omics measurements and cardiometabolic indicators, a knowledge graph derived from over 4,000 publications, and a functioning recommendation system~\citep{codiet_reporting}. In the pilot cohort, \citet{garcia2026dbs} studied fatty-acid prediction, risk discrimination and dietary associations. \citet{gil2026} compared nuclear magnetic resonance (NMR) instruments. A separate oily-fish intervention investigated the performance of dried blood spots as intake markers~\citep{garcia2025dbs}. One apparent match in a search for causal learning can be excluded immediately. \citet{he2026} compared 14 methods on a simulated Krebs cycle. The benchmark used no CoDiet participant data.

\paragraph{The later randomised trial.}
The Valencia registration links the recommender to earlier WP2 associations and dietary guidance~\citep[p.~4]{codiet_val_registry}. The multicentre WP5 protocol published on 9 December 2026 plans to allocate 420 adults in a two-to-one ratio to personalised or general advice for 12 weeks. Both arms use EAT--Lancet dietary targets. The primary outcome is change in the Healthy Eating Index 2020 score~\citep{lu2026}. Randomisation can identify the effect of assigning the advice programme. Its messages can work through attention, timing, adherence or food selection. A successful trial would leave those pathways to be separated and the effects of particular substitutions to be established.

The distinction bears directly on the verdict. The grant remained active at the cutoff. The causal-learning strand had failed by that date to deliver the specific public scientific result described above. That failure is already assessable. The reports document the choice of methods, the data that entered them and the interpretations attached to their outputs. The methodological case rests on those positive facts as well as the publication search.

\subsection{Author's standpoint}

I participated in CoDiet at the Czech Technical University in Prague. I repeatedly raised methodological objections with the university's principal investigator, who, from my understanding, communicated that research priorities were publishing on his preferred mathematical interests rather than attempting to address the goal of the project. I left the project when the opportunity arose and the methodological direction I challenged remained in place. This is my first-hand account of the methodology of CoDiet, and its technical arguments can be checked against the public documents and the calculations supplied with this article.

\section{An ontology of the observations}\label{sec:ontology}

A variable needs three descriptions before it can enter a causal model. What role does it play in the proposed intervention? On what time scale does the underlying quantity change? When and how was it measured? A metabolite can change in minutes and be assayed twice. A camera can take a frame every two seconds and observe no physiological response at all. Confusing these descriptions leads directly to the errors examined in Section~\ref{sec:avoid}.

\subsection{One participant, two panels and an irregular history}

For the common paired biological outcomes, write the data for participant $i$ as
\begin{equation}
 {\cal O}_i=\bigl(A_i,Y_i(0),M_i,\{(s_{ik},C_{ik})\}_{k=1}^{K_i},Y_i(T_i)\bigr).
 \label{eq:record}
\end{equation}
Here $A_i$ contains background information, including study site and pre-existing characteristics. The vectors $Y_i(0)$ and $Y_i(T_i)$ collect the assayed biological quantities at the initial and final sample times. $M_i$ describes recording opportunities and usable coverage. $C_{ik}$ is the estimated content of a dietary event at time $s_{ik}$. The underlying intake $U_i(t)$ and the evolving physiological state $H_i(t)$ must be distinguished from their measurements. A minimal observation model is
\begin{equation}
 C_{ik}=h_C(U_i(s_{ik}),\zeta_i)+e^C_{ik},\qquad
 Y_i(t)=h_Y(H_i(t),A_i)+e^Y_{it},\quad t\in\{0,T_i\}.
 \label{eq:measurement}
\end{equation}
Here $\zeta_i$ records calibration conditions and the $e$ terms describe measurement errors. Camera data enter only the input equation. The number of usable dietary events, their spacing and their reliability vary. A recording gap is compatible with both fasting and an unrecorded meal.

\begin{figure}[tb]
\centering
\includegraphics[width=\linewidth]{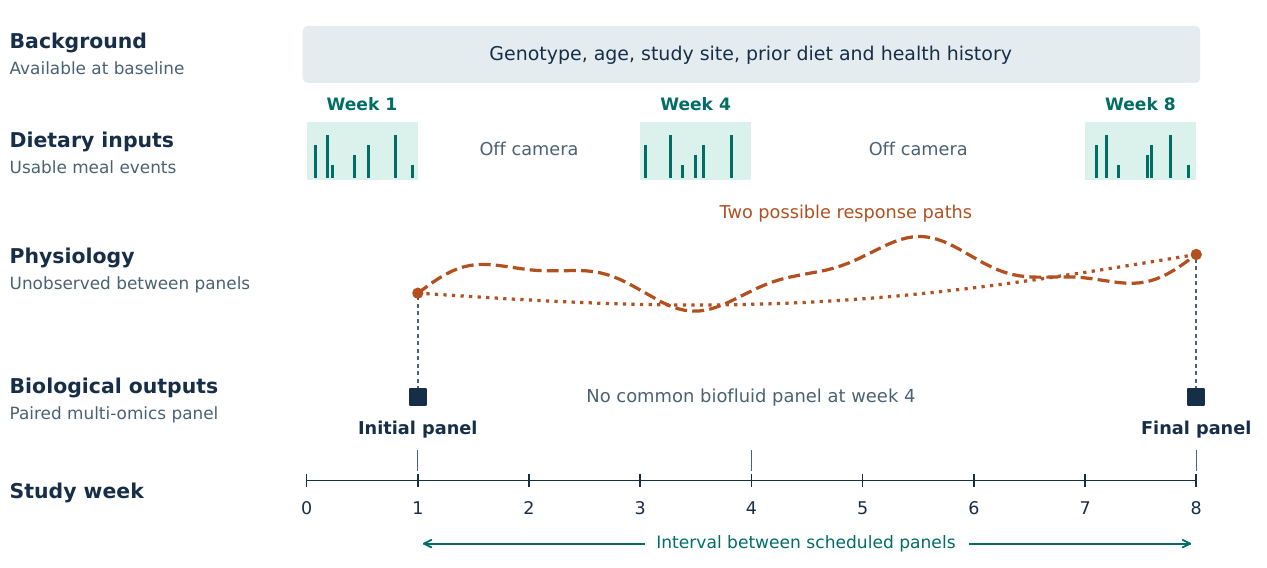}
\caption{The pilot's measurement schedule. The green bands show camera windows. The vertical marks represent illustrative meal events. The two dashed or dotted paths are possible biological histories consistent with the same endpoint values. The diagram adapts the author's \emph{Dynamic PGM Plus} ontology to the published pilot design~\citep{hill2025codiet,codiet_dmp}.}
\label{fig:ontology}
\end{figure}

The published pilot spans eight weeks. Monitoring took place in weeks 1, 4 and 8. The first and last monitoring periods ended with specimen collection~\citep{hill2025codiet,codiet_pilot_registry}. D3.3 specifies a nominal frame rate of 0.5 frames per second during camera use~\citep[p.~16]{codiet_dmp}. The irregularity arises in the observed eating events and their coverage. Week~1 intake precedes the first panel. It can describe prior diet but cannot be assigned to the subsequent exposure interval. A study lasting eight weeks can consequently have about seven weeks between scheduled panels. The exact interval for analysis is the difference between actual specimen timestamps. A fatty-acid study describes its paired collections as eight weeks apart~\citep{garcia2026dbs}.

Device measurements at the middle visit and a separate mixed-meal investigation at Imperial provide information for their own outcomes. For the joint endpoint panel in Figure~\ref{fig:ontology}, the programme observed one change vector per paired participant. The activity and sleep time series used in D3.4 constitute a different observation scheme. A complete-trajectory DBN, as in the earlier methodological exposition of \citet[Section~1]{kungurtsev2024dbn}, assumes a state vector observed at every step. Applying its transition likelihood to the common assay panel would require a model for the missing states.

\subsection{The dimensions of the data actually used}

The most informative exact dimensions belong to the analysis for which a graph was reported. D3.4, page~5, describes seven days of activity measurement with dietary recall starting on day three. The investigators kept records with complete self-report. They selected three sleep variables, five activity variables and eight dietary or energy variables from Intake24. Thus the example has \textbf{30 records by five days by 16 variables}. Some people contributed repeatedly. The report gives fewer than 30 distinct individuals without specifying the count~\citep{d34}. Those records contain at most $30(5-1)=120$ adjacent within-record transitions. An analysis of their dependence must retain participant identity. This graph used dietary recall. It contained no endpoint omics outcomes.

\begin{table}[tb]
\caption{Denominators and dimensions in the primary records. Assay coverage, file columns, records and people have different units. Multiple assays can concern the same person.}
\label{tab:dimensions}
\small\centering
\begin{tabularx}{\linewidth}{@{}L{3.45cm}L{3.85cm}X@{}}
\toprule
Source & Reported number & What the number measures\\
\midrule
D3.3, pp.~9--10 & 200 planned, 194 required & Four-country pilot and its power calculation for one correlation~\citep{codiet_dmp}.\\
Partner report & 180 individuals & People reported to have piloted the tools across four countries~\citep{codiet_auth2026}.\\
D3.4, p.~5 & 30 records, 16 features, five days & Single-site sleep, activity and food-recall example, with repeated contributors~\citep{d34}.\\
Fatty-acid analysis & 139 adults, 107 paired & Analysis-specific cohort and paired specimens~\citep{garcia2026dbs}.\\
NMR comparison & 238 samples, 124 people & CoDiet component of the two-cohort instrument study~\citep{gil2026}.\\
D3.3, p.~11 & $>600{,}000$ variants, $>935{,}000$ CpG sites & Planned genotype and methylation coverage. Repeat methylation was planned in a subsample~\citep{codiet_dmp}.\\
D3.3, pp.~15--18 & 42, 232, 15, 40 and 74 fields & Planned fatty-acid, body-composition, accelerated photoplethysmography, heart-rate variability and questionnaire files respectively~\citep{codiet_dmp}.\\
WP5 protocol & 420 planned & Separate randomised comparison of advice programmes~\citep{lu2026}.\\
\bottomrule
\end{tabularx}
\end{table}

The distinction between the 16 selected variables and the candidate catalogue is central. My estimate during the project placed the combined nutritional, background, putative mediator and outcome features in the tens to hundreds of thousands. D3.3 describes individual platforms with even greater raw coverage. Quality control, overlapping exports, repeated assays, missingness and pathway aggregation determine which variables enter a particular analysis. The public records I examined supply neither the final joined column count nor the number of participants complete on all retained assays. An exact all-assay pair $(n,p)$ requires a versioned feature dictionary and a participant-by-assay availability table. These should have been published alongside the modelling claims. I use $p=10{,}000$ and $100{,}000$ as explicit scale scenarios.

\subsection{Which quantities can be intervened upon?}

Let $Z$ denote an assigned recommendation, $U$ the food actually consumed and $C$ the measured record. For the observational pilot, a person chooses $U$ in light of appetite, prior health, medication, income and opportunity. In a trial one may randomise $Z$ while $U$ remains subject to adherence. Treating food intake as a fully observed exogenous treatment would assume away both selection and measurement error. The generic treatment category in D4.2, pages~8--9, needs precisely this correction before it can be applied to diet.

The time index also changes a quantity's causal role. Baseline insulin may inform a decision and confound a diet--response comparison. Subsequent insulin may mediate part of the response. Adjusting for both by default could remove the pathway of interest. A latent health state can organise the model, but its meaning has to come from a specified measurement relation and external physiological evidence. A model that labels every column a node has yet to make any of these decisions.

\section{Two methodological choices that should have been ruled out}\label{sec:avoid}

Assume that the person organising the work understands statistics at the level of a bachelor's degree and genuinely wants to solve the stated problem. Give that person the measurement schedule, the intended sample size and the list of assays. What should they rule out before committing the clinical programme to an algorithm? The test is prospective. It requires no inside knowledge about the conduct of the project and no inference about anyone's motives.

Two questions suffice. Can the sample distinguish the proposed relationships? Can the observations distinguish models that imply different consequences of a dietary intervention? Each question exposes a different error. All numerical experiments below were run for this article on synthetic observations. They evaluate stated assumptions. The findings about what the consortium did come from its own reports.

\subsection{Methodology to avoid I. Exact DAG learning as the route to clinical discovery}\label{sec:exact}

\subsubsection{The actual graph and the meaning of its arrows}

D3.4 presents its participant analysis as a motivating example. The authors recognised the small sample, reduced the variables by hand, removed some linear dependencies and standardised the retained columns. They ran ExDBN with default parameters, illustrated two further penalty choices and compared the result to ExMAG, which allows for latent confounding. The 16-variable analysis makes it possible to ask whether the resulting graph conveys the kind of causal knowledge the project sought.

Consider the report's interpretation of the ExMAG edge from sleep efficiency to total sleep time~\citep[pp.~5, 7--8]{d34}. Write $S$ for minutes asleep, $B$ for minutes in bed and $E=S/B$ for efficiency as a proportion. For a person asleep for 360 of 480 minutes, $E=0.75$. There are at least two ways to reach $E=0.90$. Keeping time in bed at 480 minutes requires 432 minutes asleep. Keeping sleep at 360 minutes and reducing time in bed to 400 minutes gives the same efficiency. The purported intervention has two answers, a gain of 72 minutes and a gain of zero. No refinement of the graph score can decide which action was meant.

The carbohydrate--sugar arrow is especially instructive. D3.4, page~7, lists assumptions of independence between basic food components with an explicit exception for carbohydrate and sugar. The report then credits ExMAG with identifying the effect of carbohydrate intake on sugar intake. The exception singled out just the pair for which the definitions themselves predict a dependence. Write total carbohydrate in consistent units as $C=S_g+R$, where $S_g$ is sugar and $R$ is the remaining carbohydrate. Adding 20 grams of sugar and adding 20 grams of starch can both raise $C$ by 20 grams. The implications for sugar differ by 20 grams. Even independently varying components generate an association because
\[
 \Cov(C,S_g)=\Var(S_g)+\Cov(R,S_g).
\]
A large association is compatible with zero covariance between the components. The relevant intervention must specify the component changed, its replacement and any energy constraint. Calling the aggregate a cause of its own component leaves the intervention undefined.

D3.4 also discusses moderate activity and step count, acknowledges a possible lifestyle confounder and flags a fibre--vigorous-activity relation as a likely false positive~\citep[p.~6]{d34}. Those cautions are warranted. The report nevertheless treats other relations as causal on the strength of their plausibility. Sleep duration and carbohydrate composition show why that standard fails. A relation can be obvious precisely because two variables share a definition. The right first operation is to inspect the construction of the variables. The report offers explanations for the selected arrows after fitting. It gives neither a participant-level stability analysis nor a multiplicity-adjusted significance assessment for those arrows. The percentage of significant edges in this fit is therefore unknown.

\subsubsection{What the integer programme actually certifies}

A directed acyclic graph (DAG) has no directed cycle. In a Bayesian network its arrows specify the factorisation $p(x)=\prod_j p(x_j\mid x_{\Pa(j)})$, where $\Pa(j)$ denotes the parents of variable $j$. ExDAG fits a linear model using a binary edge indicator $e_{jk}$ and a real coefficient $B_{jk}$. In schematic form one of its objectives is
\begin{equation}
 \min_{B,e}\ \|X-XB\|_F^2+\lambda\sum_{j\ne k}e_{jk},
 \qquad -Me_{jk}\leq B_{jk}\leq Me_{jk}.
 \label{eq:miqp}
\end{equation}
The diagonal is zero and each directed cycle $C$ must satisfy $\sum_{(j,k)\in C}e_{jk}\leq |C|-1$. The solver adds violated cycle inequalities during the search. ExDBN adds lagged regressors $X_{-\ell}A_\ell$ to the fitted value and allows additional penalty choices~\citep{rytir2024exdag,rytir2024exdbn}. Contemporaneous arrows must remain acyclic. Lagged feedback can run forward in time.

The authors avoided the cost of listing every cycle in advance. Their formulation still has
\begin{equation}
 m(p,L)=p(p-1)+Lp^2
 \label{eq:positions}
\end{equation}
possible coefficient positions for $p$ variables with $L$ unrestricted lags. At $p=16$ the static and one-lag totals are 240 and 496. At $p=10{,}000$ they are $99{,}990{,}000$ and $199{,}990{,}000$. At $p=100{,}000$ the one-lag total reaches $19{,}999{,}900{,}000$. A single dense $100{,}000\times100{,}000$ array of eight-byte coefficients occupies 80 decimal GB before binary variables, constraints and solver storage. The general structure-learning problem is NP-hard~\citep{chickering2004large}. The direct dimensions of this formulation are the more useful objection.

D3.4 describes synthetic ExDBN experiments with at most 25 time series~\citep[p.~4]{d34}. The 2025 ExDBN paper reports a simplified benchmark reaching 80 variables with $5p$ samples, a 22-hour time limit and a 128~GB memory limit~\citep[Section~4.3]{rytir2024exdbn}. The paper's own budget is already substantial at that scale. The all-feature scenarios above are arithmetic calculations. D3.4 addressed scale by selecting 16 variables for its demonstration. No public record I found describes an attempt to fit the entire assay catalogue. The central question then becomes why those variables and restrictions are sufficient for the desired intervention. Neither these nodes nor their fitted edges describe the effect of diet on the paired biological panel.

\paragraph{A solver gap is an invalid criterion for selecting a scientific penalty.}
ExDAG screens penalties by the rate at which the optimality gap closes in 15-minute runs~\citep[Section~5.2]{rytir2024exdag}. ExDBN suggests choosing the configuration with the better gap when ground truth is unavailable~\citep[Section~4.3]{rytir2024exdbn}. For a fixed $\lambda$, an incumbent value $U_\lambda$ and a valid lower bound $L_\lambda$ give $L_\lambda\leq J_\lambda^*\leq U_\lambda$. This bounds the remaining optimisation error for that objective. Changing $\lambda$ changes the objective.

A one-edge example settles the point. Suppose including the edge reduces the training sum of squares by 10. A penalty of 1 selects it and a penalty of 11 discards it. Solve both problems to optimality. Both gaps are zero. The resulting graphs disagree. Moreover a sufficiently large penalty can make an empty graph especially easy to certify. Selecting a penalty by solver progress rewards computational convenience without measuring scientific accuracy. Prediction needs a prediction loss evaluated on new participants. Structural claims need recovery and sensitivity checks. Intervention claims need an identifying design. An optimisation certificate supplies none of these criteria.

\subsubsection{What exact optimisation buys on dense graphs}

To isolate optimisation error, I compared exact subset dynamic programming~\citep{silander2006exact} with greedy additions, deletions and reversals on the same Gaussian score. This is an independent comparison of search principles. It uses no project solver timings. In each simulated DAG, 60\% of the possible forward edges in a random order were present, rounded to the nearest integer. Signs were equiprobable, absolute coefficients uniform on $[0.15,0.45]$, and innovations independent standard normal. Both learners allowed all parent sets without an in-degree limit. The generating order was withheld. The score, up to constants, was
\begin{equation}
 S(G)=-\tfrac{n}{2}\sum_j\log\widehat{\sigma}_j^2
       -\tfrac{\log n}{2}|E(G)|,
 \label{eq:bic}
\end{equation}
where $\widehat{\sigma}_j^2$ is the residual mean square with an intercept and $|E(G)|$ counts edges. The exact recursion tries every possible final node of a topological order and uses the best parent subset among the remaining nodes. Greedy search starts empty and accepts the best legal improvement. Skeleton $F_1$ compares adjacencies without direction, giving $2\,\mathrm{TP}/(2\,\mathrm{TP}+\mathrm{FP}+\mathrm{FN})$.

\begin{table}[tb]
\caption{Dense Gaussian DAGs. Each row summarises 40 independent graphs and datasets. Gains equal exact minus greedy. Parentheses give Monte Carlo standard errors of the paired $F_1$ gain. The last column counts cases with a strictly higher score and lower $F_1$ under exact search.}
\label{tab:dag}
\centering\small
\begin{tabular}{@{}rrrrrrrr@{}}
\toprule
$n$ & $p$ & Edges & Score gain & Exact $F_1$ & Greedy $F_1$ & $F_1$ gain (SE) & Reversals\\
\midrule
107 & 6 & 9 & 0.72 & 0.798 & 0.782 & +0.016 (0.012) & 5/40 \\
107 & 10 & 27 & 2.97 & 0.735 & 0.715 & +0.020 (0.007) & 10/40 \\
107 & 14 & 55 & 10.85 & 0.686 & 0.665 & +0.021 (0.007) & 13/40 \\
200 & 6 & 9 & 0.83 & 0.859 & 0.845 & +0.014 (0.011) & 5/40 \\
200 & 10 & 27 & 6.53 & 0.807 & 0.789 & +0.018 (0.009) & 11/40 \\
200 & 14 & 55 & 14.72 & 0.768 & 0.751 & +0.017 (0.008) & 17/40 \\
\bottomrule
\end{tabular}
\end{table}

Exact search improved mean skeleton $F_1$ in all six settings. That is the strongest case for using it as a reference on small problems. At $n=200,p=14$, it gained 14.72 score units and 0.017 in mean $F_1$. In 17 of 40 replications the better score accompanied a worse skeleton. A graph declaring every pair adjacent would score $110/146=0.753$ on this dense design. The exact mean was 0.768. Even adjacency recovery is a demanding statistical task once the advantage obtained from edge prevalence is counted. Orientation and intervention effects require further evidence.

\subsubsection{The power calculation was for one correlation}

D3.3 reports that a two-sided test of zero correlation against $\rho=0.20$, with level 0.05 and power 0.80, requires 194 participants. It gives achieved power 0.800084~\citep[p.~10]{codiet_dmp}. This calculation answers a sensible question about one prespecified association. It provides no sample-size justification for a search over the candidate network.

For $p$ features there are $m=p(p-1)/2$ unordered pairs. At $p=100{,}000$, unadjusted 5\% tests under the global null give an expectation of 249,997,500 false positives. Linearity of expectation makes this true even when the tests are dependent. For comparison, control the probability of any false rejection at 0.05 by Bonferroni. Under independent bivariate normal observations the exact null cutoff for the absolute sample correlation is
\[
 c=\frac{t_*}{\sqrt{t_*^2+n-2}},\qquad
 t_*=F_{t_{n-2}}^{-1}\bigl(1-0.025/m\bigr).
\]
Table~\ref{tab:power} shows the cost of demanding a simultaneous guarantee. Each entry gives power for one specified signal within a family of the stated size. The first row for each $n$ tests just one pair.

\begin{table}[tb]
\caption{Marginal screening. Entries under $\rho$ give rejection probabilities in percent, using 200,000 independent draws from the Gaussian sample-correlation law per $(n,\rho)$. A zero means no detections in those draws. The largest possible Monte Carlo standard error is 0.112 percentage points.}
\label{tab:power}
\centering\small
\begin{tabular}{@{}rrrrrrr@{}}
\toprule
$n$ & $p$ & Pairs & Cutoff $c$ & $\rho=.20$ & $\rho=.30$ & $\rho=.50$\\
\midrule
30 & 2 & 1 & 0.361 & 18.683 & 37.096 & 82.820 \\
30 & 16 & 120 & 0.603 & 0.574 & 2.345 & 23.267 \\
107 & 2 & 1 & 0.190 & 54.564 & 88.770 & 99.984 \\
107 & 1,000 & 499,500 & 0.488 & 0.041 & 1.167 & 57.327 \\
107 & 10,000 & 49,995,000 & 0.548 & 0.002 & 0.101 & 25.507 \\
107 & 100,000 & 4,999,950,000 & 0.598 & 0 & 0.004 & 7.651 \\
200 & 2 & 1 & 0.139 & 81.461 & 99.155 & 100.000 \\
200 & 1,000 & 499,500 & 0.366 & 0.558 & 15.113 & 99.040 \\
200 & 10,000 & 49,995,000 & 0.415 & 0.044 & 3.245 & 93.703 \\
200 & 100,000 & 4,999,950,000 & 0.457 & 0.002 & 0.498 & 78.801 \\
\bottomrule
\end{tabular}
\end{table}

Consider a cross-sectional calculation on the scale of D3.4. Imagine taking one daily vector from each of 30 independent people. For a true correlation of 0.20 the chance of detection falls from 18.68\% for a single pair to 0.574\% after adjusting for the 120 pairs. These 120 pairs of variables are distinct from the 120 possible transitions in the actual records. Estimating the precision of the longitudinal analysis requires the participant identifiers and within-person dependence structure.

At $n=200$, changing the question from a single test to the widest search reduces power for $\rho=0.20$ from about $81\%$ to about $0.002\%$. Strong signals survive. Allowing a controlled false-discovery rate, organising tests by pathway or reducing the family prospectively changes the threshold. Each choice entails a decision about the error a scientific claim can tolerate.

\paragraph{How many conditional edges pass a test?}
A second experiment gives the learner the correct temporal direction and a fully observed pair of states. For each person draw $X_i\sim N(0,I_p)$ and $Y_i=B^\mathsf{T}X_i+\varepsilon_i$, with independent $\varepsilon_i\sim N(0,I_p)$. Each response has $k=0.6p$ random parents, each assigned a coefficient $+1/\sqrt{k}$ or $-1/\sqrt{k}$ independently. Each response has unit signal variance and unit noise variance at every dimension. As degree rises, a fixed total signal is distributed over more parents. This is a dense, weak-individual-effect regime.

I fitted every response to all $p$ predictors with an intercept and tested all $p^2$ slopes using ordinary two-sided $t$ tests. There was no screening or selection of favourable outcomes. Table~\ref{tab:dense} reports both nominal and familywise significance. The graph has no same-time edges by construction. Giving the analyst its ordering and complete observations removes two difficulties that arise in clinical discovery.

\begin{table}[tb]
\caption{Significance in dense one-transition graphs. The nominal and adjusted percentages use all $p^2$ candidate edges as denominator. The cutoffs are .05 and $.05/p^2$. Recall uses the $0.6p^2$ true edges as denominator after adjustment. The last column totals true and all adjusted discoveries over 200 independent graphs per row.}
\label{tab:dense}
\centering\small
\begin{tabular}{@{}rrrrrrr@{}}
\toprule
$n$ & $p$ & Residual df & Nominal (\%) & Adjusted (\%) & Recall (\%) & True / all\\
\midrule
107 & 10 & 96 & 60.34 & 38.6950 & 64.4500 & 7,734 / 7,739 \\
107 & 30 & 76 & 33.84 & 1.2128 & 2.0157 & 2,177 / 2,183 \\
107 & 50 & 56 & 18.28 & 0.0930 & 0.1523 & 457 / 465 \\
107 & 100 & 6 & 5.54 & 0.0003 & 0.0003 & 4 / 6 \\
200 & 10 & 189 & 61.95 & 58.5700 & 97.5833 & 11,710 / 11,714 \\
200 & 30 & 169 & 53.49 & 9.1383 & 15.2278 & 16,446 / 16,449 \\
200 & 50 & 149 & 37.97 & 1.1034 & 1.8387 & 5,516 / 5,517 \\
200 & 100 & 99 & 16.93 & 0.0260 & 0.0428 & 514 / 520 \\
\bottomrule
\end{tabular}
\end{table}

At $n=200,p=100$, 16.93\% of the fitted slopes reached nominal significance. Only 0.0260\% survived adjustment, equivalent to 2.6 discoveries per graph out of 10,000 candidates. At $n=107,p=100$ there were six adjusted discoveries across all 200 graphs, four of them true. For $p=200$ at either sample size, the unrestricted regressions are underdetermined and have no residual degrees of freedom. Significance is then undefined. Reporting zero discoveries would conceal the breakdown of the estimator.

This last obstruction follows from linear algebra. A centred design has rank at most $n-1$. For a response with $k$ candidate parents and an intercept the coefficient nullspace has dimension at least $k+1-n$ whenever this number is positive. In particular, even an oracle supplying the correct 2,000 parents to a regression with 200 participants leaves at least 1,801 unconstrained directions. Assuming few relevant parents can change the problem radically~\citep{kalisch2007pc,wainwright2009limits}. The responsibility for justifying that assumption rests with the scientist who invokes it. The dense examples quantify the cost when such a guarantee is unavailable.

\subsection{Methodology to avoid II. A multiscale SEM without an identification argument}\label{sec:sem}

The second mistake was to propose learning a detailed physiological time course from a design that observes its molecular endpoints. D4.2, Section~3.3, writes a structural equation model (SEM) with fast states $V$, intermediate states $W$, slow states $X$, delayed responses, integrals and nonlinear observation functions. It considers a grid with a time point for every observation and a three-point representation with summaries in the middle~\citep[pp.~9--10]{codiet_d42}. This was a modelling proposal. The documented participant fits in D3.4 address other variables.

An endpoint regression is itself a possible structural equation. The objection concerns the unrestricted hidden dynamics and the causal meaning attached to them. To see the problem, suppose the inputs are known perfectly, measurement noise is simple and there is only one state. Even under these favourable conditions the inverse problem can fail.

\subsubsection{Identical observations, incompatible advice}

Consider an exposure $u_i$ constant within each participant, a common known initial state zero and a common follow-up $T$. Let
\begin{equation}
 \dot x_i(t)=\{\beta u_i-x_i(t)\}/\tau,\quad x_i(0)=0,\quad
 Y_i(T)=x_i(T)+\varepsilon_i,\qquad \tau>0.
 \label{eq:ode}
\end{equation}
Take an error law independent of the input and identical under every model. The observable conditional mean is $b_Tu_i$, where
\[
 b_T=\beta(1-e^{-T/\tau}).
\]
For every positive $\tau$, the choice $\beta=b_T/(1-e^{-T/\tau})$ gives the same distribution of all observed data. An arbitrarily large sample at that horizon can estimate $b_T$ very precisely while leaving the response time undetermined.

Now ask an operational question. How much benefit would remain if the participant adopted the change only in the final week? For a unit exposure the fitted answer is
\begin{equation}
 b_7=b_T\frac{1-e^{-7/\tau}}{1-e^{-T/\tau}}.
 \label{eq:late}
\end{equation}
Set $T=49$ days as a schematic interval between the ends of weeks 1 and 8. At $b_T=1-e^{-49/84}$, response times of three and 84 days predict terminal changes of 0.399 and 0.080 under late adoption. A decision requiring a change above 0.20 would reverse between the two models. Under the original exposure design their likelihoods coincide exactly. This is a failure of identification with a direct cost for decision making.

\begin{figure}[tb]
\centering
\includegraphics[width=\linewidth]{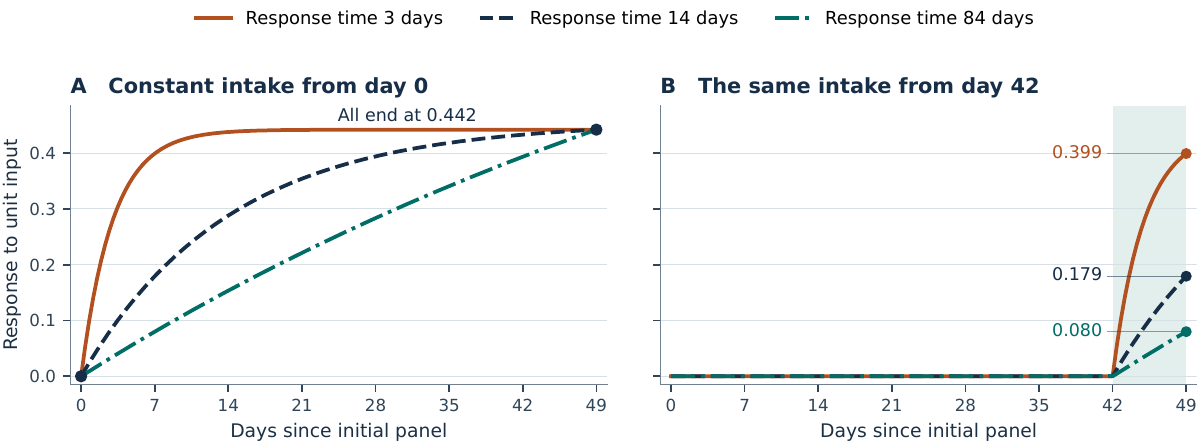}
\caption{Three exact solutions of Eq.~\eqref{eq:ode}. Each model has its own equilibrium coefficient. All agree at both observations under constant unit intake (A). Their predictions differ by a factor of almost five when the same unit change starts in the final week (B). The curves are analytical illustrations.}
\label{fig:paths}
\end{figure}

The example also indicates how to fix the design. With error-free varying baselines the same system gives
\[
 x_i(T)=a\,x_i(0)+b_Tu_i,\qquad a=e^{-T/\tau}.
\]
If baseline and exposure vary independently enough to separate their coefficients and the error assumptions hold, $\tau=-T/\log a$ and $\beta=b_T/(1-a)$ for $0<a<1$. An intermediate specimen, controlled variation in timing or an externally calibrated rate may also separate the models. A design-specific argument of this kind should have accompanied the proposed dynamics. The special conditions under which two-slice causal learning is possible make this obligation particularly clear~\citep{gong2015subsampled,hyttinen2016subsampled,wu2024twoslices}.

\subsubsection{Irregular exposure cannot supply the missing responses}

Allow a separate history of $d$ inputs for every participant and let the final change in one response depend on time-varying lag weights. Expanding each lag kernel in $q$ basis functions gives
\begin{equation}
 \Delta Y_i=\sum_{j=1}^d\sum_{\ell=1}^q
 \theta_{j\ell}\underbrace{\int_0^{T_i}\psi_\ell(T_i-s)U_{ij}(s)\,ds}_{\Phi_{i,j\ell}}
 +\varepsilon_i,\qquad \rank(\Phi)\le n .
 \label{eq:kernel}
\end{equation}
With 50 inputs, seven weights per input and 200 complete participants, the $200\times350$ matrix has a nullspace of dimension at least 150. Any perturbation along it preserves all fitted means. It can change the predicted response to a new history outside the observed row space. Additional images refine the entries in that matrix. Only extra participants, additional independent response constraints or restrictions on the kernels can remove the rank deficit in this design. Other outcomes help once the model specifies the restrictions they share.

A DBN represents a sequence by repeating a graphical model for the transition from one state to the next. For a DBN on a finer grid, let $H_{0:m}$ denote a participant's latent path and condition, for simplicity, on the true input history $u$. The endpoint likelihood has the form
\begin{equation}
 \int p(h_0\mid A)\,p(y_0\mid h_0)
 \left\{\prod_{j=1}^m p_{\Delta_j}(h_j\mid h_{j-1},u,A)\right\}
 p(y_T\mid h_m)\,dh_{0:m}.
 \label{eq:likelihood}
\end{equation}
Here $\Delta_j$ is the elapsed time on that step. Adding intermediate states changes the integral and its assumptions. There are still only two observed panel factors. Treating interpolated states as observed outcomes would manufacture precision. For example, duplicating each of 200 independent pairs 49 times in simple regression leaves the slope unchanged while multiplying the conventional standard error by $\sqrt{198/9798}\simeq0.142$. This calculation illustrates a potential error in constructing a grid. The reports do not document such duplication.

\subsubsection{A short interval does not make the dose response linear}

D4.2, page~10, argues that nonlinear forms of the slow vector field offer no gain because the observation interval is short. I used this argument in my earlier conceptual formulation. It is mathematically wrong. With a smooth vector field and a locally smooth input,
\[
 H(t+h)=H(t)+h f\{H(t),U(t),A\}+O(h^2).
\]
The expansion is in elapsed time $h$. If $f(H,U)=-H+U^2$, then the quadratic term $hU^2$ enters at first order. Saturation and interactions survive the same argument. For slow responses, $1-e^{-T/\tau}\simeq T/\tau$ also makes the measured change small relative to an equilibrium effect. The short interval can reduce power at the very time it is being invoked to simplify the model. A linear approximation in dose must be justified over the observed exposure range.

\section{What a defensible programme would have done}\label{sec:alternative}

Retain the assumption of elementary statistical competence and a genuine intention to answer the nutrition question. Which measurement would most improve the decision about diet? Another camera week can improve exposure measurement. A midpoint blood sample can separate kinetic hypotheses. Another randomised dietary arm can identify a comparison that was absent. These expenditures address different problems. A design review should have required the investigators to say which result would change the advice and which proposed observation could change that result.

Several of the ingredients below were already present in CoDiet. D4.2 discusses uncertainty, prior knowledge, aggregation and metaheuristics. D3.4 explicitly recognises irregularity and confounding. D4.3 experiments with external evidence. The period~2 report describes Gaussian process priors informed by scientific knowledge~\citep{codiet_d42,d34,d43,codiet_reporting}. The failure was to allow the causal claims to outrun the information those methods could extract. The alternative is a sequence in which each scientific decision limits the next computation.

\subsection{Define an effect before searching for a graph}

A workable first target might be the mean change in one fasting lipid measure from replacing a specified daily portion of refined cereal with an energy-matched whole-grain alternative for seven weeks, compared with retaining the original portion. The comparator, portion, menus, eligible population, timing of the blood draw and permissible co-interventions would be fixed prospectively. This example proposes a study question. The choice of marker and duration requires independent evidence about its response.

For two regimes $g_1$ and $g_0$ define $\psi=\E\{Y_T^{g_1}-Y_T^{g_0}\}$. One possible observational strategy for a \emph{baseline} choice of regimen $D$ uses pre-exposure variables $A$ and the standardisation formula
\begin{equation}
 \psi=\int \{\E(Y_T\mid D=1,A=a)-\E(Y_T\mid D=0,A=a)\}\,dP(a).
 \label{eq:standardise}
\end{equation}
The equality requires a well-defined intervention, consistency, conditional exchangeability and sufficient support for both choices at the relevant $a$~\citep{hernan2020whatif,pearl2009causality}. Before fitting, inspect overlap, reasons for food selection and the ability to measure the exposure. If a person's changing health affects subsequent eating, baseline adjustment may fail. A time-varying causal analysis then needs the corresponding histories of confounders and a sequential identification argument. If those histories are missing, randomise the dietary contrast or restrict the objective to a descriptive endpoint association.

The first statistical comparator should be a prespecified regression of the final marker on its baseline value, the dietary contrast and a few justified covariates. It estimates an association by default. Equation~\eqref{eq:standardise} describes the further warrant for an intervention interpretation. Personalisation should enter through a small set of prospectively justified effect modifiers, with partial pooling and a test of improvement over the common rule.

\subsection{Model irregular intake on its own time scale}

Represent intake as a marked sequence of meals with times, amounts and composition. A marked point process can model when meals occur and the conditional distribution of their contents~\citep{aiello2022meals}. Record separately when the camera was worn, whether the image was usable and how food recognition and portion estimation were calibrated. Smooth habitual intake curves can borrow information across people using functional methods for irregular observations~\citep{yao2005sparse}. A smooth curve is a model of an intake rate. An individual meal remains an event.

For a food or nutrient $j$, a biologically justified summary of intake could be
\[
 F_{ij}(\tau)=\sum_{k:\,0<s_{ik}\leq T_i}
           w_\tau(T_i-s_{ik})\,a_{ikj},
\]
where $a_{ikj}$ is the amount consumed and $w_\tau$ is a prespecified or externally informed response kernel. Average over posterior draws of the missing meals and uncertain amounts. Compare alternative assumptions about unobserved intake during gaps. A systematic tendency to remove the camera for particular meals can bias even a finely resolved model. Validation must include independent intake measurements or recovery biomarkers where available~\citep{freedman2014diet}.

Continuous-time models can use the actual intervals between observations~\citep{voelkle2012continuous,voelkle2013irregular,nodelman2002ctbn}. For example, a linear state with constant input on an interval obeys $H(t+\Delta)=e^{F\Delta}H(t)+\int_0^\Delta e^{F(\Delta-s)}Bu(t+s)\,ds$ in the absence of process noise. The transition changes with $\Delta$. Treating a two-hour and a two-week gap as one identical step imposes a false time scale. The method is appropriate once a small state and its observation law have been justified.

\paragraph{An experiment on the value of timing.}
I simulated 49 daily inputs per person as a standard normal person effect plus 0.6 times a stationary, unit-variance Gaussian autoregression with coefficient 0.6. The state followed Eq.~\eqref{eq:ode} with $\beta=1$ and daily varying inputs, integrated exactly for each day. The final measurement had independent Gaussian error with standard deviation 0.5. Four days were observed uniformly without replacement in each of days 15--21 and 43--49, with independent noise of standard deviation 0.2. This is a stylised two-window design. The eight observed days are a simulation choice.

I interpolated inputs linearly between observations and extended the nearest observation beyond each end. Each regression used an intercept and one summary. The complete-history comparator used the exact response kernel on the full series. The other three used the reconstructed series with the true kernel, a time average or the other time constant. The comparison predicts the endpoint retrospectively from the completed exposure period. Each fit was tested on 1,000 independent people, with 100 repetitions per setting.

\begin{table}[tb]
\centering\small
\caption{Mean test root mean squared error. The first predictor has complete intake. The remaining predictors use the same eight noisy readings. The alternative kernel swaps seven and 84 days.}
\label{tab:inputs}
\begin{tabular}{@{}rrrrrr@{}}
\toprule
$n$ & $\tau$ (days) & Complete & Reconstructed & Time average & Other kernel\\
\midrule
107 & 7 & 0.5039 & 0.5521 & 0.6124 & 0.5992 \\
107 & 84 & 0.5034 & 0.5181 & 0.5192 & 0.5235 \\
200 & 7 & 0.5009 & 0.5498 & 0.6113 & 0.5978 \\
200 & 84 & 0.5027 & 0.5174 & 0.5184 & 0.5226 \\
\bottomrule
\end{tabular}
\end{table}

At $n=200$ and $\tau=7$, using the correctly timed summary reduced error from 0.6113 for the average to 0.5498. At $\tau=84$, the corresponding errors were 0.5184 and 0.5174. The value of timing depended sharply on the kinetics. A compact summary can predict a slow endpoint almost as well as the correct kernel, leaving very little predictive evidence with which to choose a mechanism.

\subsection{Engineer latent variables with biological content}

The raw catalogue should be reduced before broad structure learning. A practical representation would group measured species by prespecified pathways, distinguish genetic background from changeable markers and model instrument, batch and site effects. For a group $b$ of assays, one can begin with
\[
 Y^{(b)}_{it}=\mu_b+\Lambda_b H_{it}+\Gamma_b Q_{it}+\epsilon^{(b)}_{it}.
\]
$H$ contains a few shared biological factors and $Q$ records technical conditions. The loadings $\Lambda_b$ can combine externally established markers with uncertain contributions. Multi-omics factor analysis supplies a useful starting point for discovering shared and assay-specific variation~\citep{argelaguet2018mofa}.

A factor needs an anchor before an investigator can give it a physiological name. For any invertible matrix $R$, $\Lambda H=(\Lambda R^{-1})(RH)$. Equivalent coordinates can produce different graphs. Fixing marker directions, units and loading restrictions resolves specific ambiguities. Test whether the same factors measure the same quantities across sites and visits. Estimate data-dependent loadings inside training folds and keep every record from a person together. A component explaining large variance can represent a batch effect. Conversely, a weakly varying marker may be the best indicator of the response to the specified diet. Assay selection must follow the contrast.

\subsection{Use a fully Bayesian DBN when a dynamic question survives}

Let $G$ denote the graph, $\theta$ its coefficients, time constants and error parameters, $H$ the latent paths, $U$ the true intake histories and $\eta$ the reliability of prior knowledge. Let $K$ collect the external evidence. A fully Bayesian specification can use
\begin{equation}
\begin{split}
 p(G,\theta,H,U,\eta\mid{\cal O},K)\ \propto\
 &p({\cal O}\mid H,U,\theta,G)\,p(H,U\mid\theta,G)\\
 &{}\times p(\theta\mid G,\eta,K)\,p(G\mid\eta,K)\,p(\eta).
\end{split}
\label{eq:posterior}
\end{equation}
Background variables and observation times are conditioned upon throughout. If recording depends on intake, the first factor includes the recording process. The second can include feedback from health to diet. Both are substantive parts of the model.

Experts should be asked which relationships are impossible, which have independent experimental support, which have evidence only from observational studies and what delay is plausible. For example, a later meal cannot cause an earlier assay. A literature association may justify investigating an adjacency with considerable uncertainty about its direction. For allowable edges $e$, an illustrative prior is
\[
 p(G\mid\eta,K)\propto {\bf 1}\{G\text{ admissible}\}
 \exp\!\left[\sum_e G_e\!\left(\alpha_e+\sum_s\eta_s K_{se}\right)\right].
\]
Here $K_{se}$ records signed evidence from source $s$. Reliability parameters require their own priors and the graph prior must be normalised for each $\eta$. Repeated extraction of one paper cannot be counted as independent support. Compare prior and posterior inclusion odds, leave out each source in turn and propagate posterior uncertainty to the target action~\citep{friedman2003bayesian,werhli2007prior,hill2012network}. Assigning probability one to an appealing pathway would predetermine the answer.

\paragraph{A fully integrated small example.}
I used six baseline variables and six next-slice variables with independent standard normal inputs and noise. In each output equation the six possible coefficients were cyclic permutations of $(.15,-.12,.10,-.08,0,0)$. There were 24 true arrows among 36 candidates. Every one of the $2^{36}$ two-slice graphs was admitted. Independent response equations reduce the exact integration to six sums over 64 parent sets. For included coefficients I used independent $N(0,.25^2)$ priors with known unit error variance. For parent set $P$ and design $X_P$, the integrated observation law is $N(0,I+.25^2X_P X_P^\mathsf T)$.

All three graph priors have expected in-degree three. The neutral prior assigns .5 to every edge. In generating order, aligned probabilities are $(.8,.8,.5,.5,.2,.2)$ and reversed probabilities are their complements. I constructed the alignment from the known truth to measure sensitivity to a reliable or mistaken expert. This is a controlled comparison of priors with the same expected density. Posterior probabilities and predictions integrate both parent sets and coefficients.

\begin{table}[tb]
\caption{Prior sensitivity over 300 datasets per sample size. Active and absent columns show mean posterior inclusion probabilities by true edge status. The Brier score averages squared probability error over 36 edges. Test risk is expected squared prediction error per response for a new person, including unit noise variance. Lower scores and risks are better.}
\label{tab:priors}
\centering\small
\begin{tabular}{@{}rlrrrr@{}}
\toprule
$n$ & Prior & Active & Absent & Brier score & Test risk\\
\midrule
107 & Aligned & 0.608 & 0.137 & 0.150 & 1.0305 \\
107 & Neutral & 0.480 & 0.364 & 0.261 & 1.0364 \\
107 & Reversed & 0.358 & 0.679 & 0.467 & 1.0465 \\
200 & Aligned & 0.633 & 0.112 & 0.145 & 1.0215 \\
200 & Neutral & 0.526 & 0.308 & 0.232 & 1.0269 \\
200 & Reversed & 0.414 & 0.618 & 0.410 & 1.0354 \\
\bottomrule
\end{tabular}
\end{table}

At $n=200$, reversing the prior raised the Brier score from 0.145 to 0.410. The prediction risk moved only from 1.0215 to 1.0354. Even under exact posterior integration, a superficially reassuring prediction error can coexist with systematically mistaken structure. In a biomedical application the expert information is therefore part of the evidence to be audited. Bayesian computation makes that dependence measurable.

\subsection{Use metaheuristics to explore large candidate sets}

Even after reduction, a DBN with hundreds or thousands of possible nodes presents a serious search problem. At this point approximate structure search has a legitimate purpose. Use the temporal ordering and physical restrictions to divide candidate moves into admissible within-slice and across-slice changes. Construct candidate lists from pathways and external evidence, retain an explicit route for adding unexpected links and vary the restrictions. In a decomposable model, cache the scores of local parent sets and update only the affected terms. Integrating a shared latent trajectory generally couples these terms, so the final scoring step must use the joint model.

Simulated annealing can accept a downhill move of size $d>0$ with probability $\exp(-d/T_s)$ at search temperature $T_s$. Tabu search can forbid immediate reversals and evolutionary methods can recombine admissible subnetworks. Banjo implements heuristic network search~\citep{dukebanjo}. \citet{dong2019genetic} illustrate a genetic algorithm for DBNs. A more directly relevant example, ScanBMA, used prior ranking and reduced Bayesian model searches for 3,556 genes measured in 97 strains at six time points~\citep{young2014scanbma}. The repeated response measurements and candidate restrictions are central to interpreting that scale.

The practical output should be a set of competing structures, with score, predictive performance and implied action recorded across restarts and computation budgets. A heuristic's visit frequency depends on its search schedule. A posterior probability requires a defined probability law and a valid integration scheme. Use heuristic solutions as starting points or as proposals with an appropriate correction, monitor between-chain agreement, and compare against exact enumeration in small blocks. If a dense model remains plausible, relaxing the candidate restrictions should be a required sensitivity analysis. A tractable graph that exists only because the disputed mechanism was excluded from the search has little scientific value.

\subsection{Distinguish added features from added evidence}\label{sec:external}

D4.3 provides a useful worked example. The investigators mapped approximately 90 NutriTech variables to a literature graph, restricted the additional entities to about 3,000, constructed a covariance matrix $\Gamma$ and used Gaussian conditional expectations to form new features. They selected 200 of these for a prediction experiment~\citep[pp.~11--13, 17]{d43}. This is a substantive attempt to use external knowledge. Its statistical meaning can be stated exactly.

For a centred input vector $f$ and unobserved entities $e$, the conditional mean is $\widehat e=\Gamma_{ef}\Gamma_{ff}^{-1}f$ when the observed block is invertible. With a fixed mapping and a common observed feature set, write the augmented design as $[X,XA]$. Then
\begin{equation}
 \operatorname{col}[X,XA]=\operatorname{col}(X),\qquad
 Xb+XAc=X(b+Ac).
 \label{eq:augmentation}
\end{equation}
The added columns leave the linear span unchanged. Their value for a penalised fit comes from changing the penalty on that span. In the augmented lasso the effective penalty on $w$ is
\[
 \Omega_A(w)=\inf_{b+Ac=w}\{\|b\|_1+\|c\|_1\}.
\]
A group of biomarkers that would be expensive to enter separately can now enter cheaply through an externally supplied combination. This gives a precise interpretation of the knowledge graph's contribution. Attaching a disease name to one such combination does not establish that the disease process was observed.

\paragraph{Two validation procedures with different meanings.}
D4.3's first two printed algorithms fit a tree on an index set $S_b$ and evaluate the squared error on that same $S_b$~\citep[pp.~6--8]{d43}. Each uses 100 resamples of 70\% of the patients. As written these algorithms estimate resubstitution error. The second also uses other post-intervention changes as predictors. Such quantities can describe coordinated responses. They are unavailable to an adviser making a decision at baseline.

The problem is visible with a fixed linear smoother. For pure noise $y$ of variance $\sigma^2 I$ and an orthogonal projection $P$ of rank $r$ on $m$ observations, the expected training error per observation is $\sigma^2(1-r/m)$. For an independent response $y'$ at the same design the expected error of $Py$ is $\sigma^2(1+r/m)$. The difference $2\sigma^2r/m$ persists as the number of resamples increases~\citep{efron2004}. The calculation illustrates optimism in a simple case. The exact bias of a fitted tree depends on its selection rule.

There is a second, independent problem. D4.3 compares distributions of resampled errors using unequal-variance $t$ tests. Even if the resamples are independent conditional on a fixed dataset, increasing their number $B$ reduces the conditional standard error of the mean as $B^{-1/2}$. Increasing $B$ from 100 to 10,000 would divide this standard error by ten without recruiting a single person. The sampling uncertainty across cohorts remains. A test of the difference between two resampling means on a fixed cohort therefore answers the wrong question about generalisation. Adjusting the resulting $p$ values at the report's false discovery rate threshold of 0.30 preserves that error~\citep{d43,bh1995}.

The later augmentation experiment on page~17 used 1,000 random 80/20 training and test splits. It reported a reduction in mean test error from 0.37 to 0.32 for the liver $T_2^*$ ratio and no considerable improvement for six other targets~\citep{d43}. This is evidence about the predictive value of that representation for one outcome. The more informative next test would compare the literature mapping against shuffled mappings of the same size, tune regularisation within the training folds and evaluate transfer to a different centre.

\paragraph{Borrowing participants and transporting effects.}
An external intervention study can add something stronger than a new parameterisation. It can supply variation in diet absent from the local data. A defensible fusion analysis states which population differences are corrected, which assays share a scale, which causal relations are assumed invariant and where the two studies have overlapping support~\citep{bareinboim2016fusion}. Dataset distillation makes the downstream task explicit and can compress information across partially overlapping medical records~\citep{kungurtsev2024distillation}. If a synthetic dataset is generated solely as $\widetilde{\cal D}=g({\cal D},Z)$ with independent randomness $Z$, the data-processing inequality gives $I(\theta;\widetilde{\cal D})\le I(\theta;{\cal D})$. Reusing a local dataset in synthetic form cannot create independent evidence about its population.

The consequences of a failed transport assumption are calculable. Suppose independent local and external estimates have laws $N(\theta,4/200)$ and $N(\theta+b,4/800)$, as for balanced two-arm contrasts with known unit variance. Use a flat prior and recommend the action when the posterior probability that $\theta>0$ exceeds .95. At $\theta=0.2$ the probability of recommending is 0.409 locally and 0.935 after pooling compatible evidence. With $\theta=-0.2$ and unrecognised external bias $b=0.4$, the pooled estimate has mean 0.12 and standard deviation $2/\sqrt{1000}$. The probability of recommending an action with a negative local effect is then 0.600. These probabilities follow directly from normal tails. The same precision that makes borrowing attractive makes a transport error consequential.

\subsection{Require a valid reward before optimising advice}

For a single decision, let $\pi_0$ be a reference policy and let $V_\pi$ measure the expected benefit of policy $\pi$, including the burden of adherence. One conservative rule retains $\pi_0$ unless
\[
 \Pr\!\left(V_\pi-V_{\pi_0}>\delta\mid{\cal O},K\right)\geq 1-\alpha
\]
for a prespecified minimum gain $\delta$. Evaluate this probability across plausible graphs, rates and transport assumptions. A recommendation that changes sign along the likelihood ridge in Eq.~\eqref{eq:late} should trigger a measurement or an experiment.

Bayesian RL becomes useful when actions occur sequentially, their assignment and timing are logged, and the observed consequences update beliefs about transitions and rewards~\citep{osband2013posterior}. Offline evaluation also requires support for the actions the proposed policy would take~\citep{rashidinejad2021pessimism}. D4.3 discusses adapting message delivery to promote adherence~\citep[pp.~22--23]{d43}. Randomising message timing could answer that question directly. A reward for engagement, a change in diet quality, a laboratory response and a reduction in disease incidence represent four different objectives. An RL system can optimise the wrong one with considerable accuracy.

\section{Fundamental challenges of causal learning}\label{sec:philosophy}

A larger sample reduces sampling error. A better estimator may extract more information from that sample. Both remedies fail when different answers to the causal question imply exactly the same distribution of observations. This raises a philosophical question that the CoDiet case makes urgent. What has a statistical model learnt when its arrows are interpreted as claims about how the world will respond to an intervention?

\subsection{What even a perfect fit leaves open}

Let $U$ be standardised intake and $Y$ a standardised endpoint. Fix $0<\rho<1$. Consider two models with independent standard normal disturbances and, in the second model, an independent standard normal background factor $H$.
\begin{align}
 {\cal M}_1:\quad &U=\epsilon_U,\qquad
 Y=\rho U+\sqrt{1-\rho^2}\,\epsilon_Y, \label{eq:m1}\\
 {\cal M}_2:\quad &U=\sqrt{\rho}\,H+\sqrt{1-\rho}\,\epsilon_U,\qquad
 Y=\sqrt{\rho}\,H+\sqrt{1-\rho}\,\epsilon_Y. \label{eq:m2}
\end{align}
Both produce the same bivariate normal observations, with unit variances and covariance $\rho$. Every predictive rule using only those observations faces the same population prediction problem. Replacing the equation for $U$ by $U=u$ gives $\E[Y\mid\doop(U=u)]=\rho u$ in the first system and zero in the second. The ambiguity survives infinite sample size. Temporal ordering also survives in both models if the background factor precedes intake and the response is measured later.

This argument identifies exactly where knowledge must enter. Excluding a common cause, restricting the error distribution or asserting a particular functional form can distinguish otherwise equivalent models. Non-Gaussian and additive-noise methods make such restrictions explicit~\citep{shimizu2006lingam,peters2014additive}. The scientific burden is to justify them for the measurements at hand. Food selection, medication and symptoms give concrete reasons to investigate confounding. A fitted mixed graph can represent a latent common cause, yet the absence of a selected bidirected edge in a small dataset cannot certify the absence of such a cause.

There is a deeper problem in the sleep example. Equations~\eqref{eq:m1}--\eqref{eq:m2} assume that the intervention itself has a settled meaning. In D3.4 two physical changes can produce the same efficiency value and different durations. A variable defined by an arithmetic relation to the outcome needs an account of which physical operation changes it. Even a perfect estimate of the joint distribution leaves that question untouched. This is why the ontology precedes the graph.

\subsection{Effects, mechanisms and the meaning of a causal claim}

\citet{kungurtsev2025cause} argue that scientific uses of the word \emph{cause} derive their content from mechanistic narratives particular to a domain. In nutrition, the same formal arrow might be read as a claim about substitution in a meal, digestion and absorption, metabolic conversion, an assay's construction or an individual's response to advice. These readings imply different counterfactuals. The ability to orient an edge under a mathematical model settles only the question that was formalised.

\citet{grace2025mechanisms} distinguish investigating a causal effect from reconstructing the processes that transmit it. Their distinction is useful here, read with the published correction to their characterisation of other approaches~\citep{grace2025correction}. A randomised comparison can support a conclusion about the average effect of assigning a particular programme even while its mediators remain disputed. A mechanistic claim requires additional evidence about the pathway. Conversely, a convincing account of a biochemical reaction may say little about the net effect of changing a person's habitual diet in the presence of substitution and compensation.

The most productive way to combine these views is to require each explanation to say what observation would count against it. The fast and slow models in Figure~\ref{fig:paths} give identical answers to one question by construction. They disagree sharply about a late change in diet. Randomising onset time or measuring the early response would expose that disagreement. Here a proposed mechanism earns scientific value by identifying a discriminating experiment. Searching for a more articulate description of the same endpoints would leave the disagreement intact.

\subsection{From a marker to prevention}

Disease prevention adds another inferential step. A biomarker may predict risk because it reflects existing pathology. An intervention that changes the biomarker may leave the pathology unchanged or affect disease through another pathway. Surrogate validity concerns the effect of an intervention on the clinical endpoint and the degree to which the marker captures that effect~\citep{prentice1989surrogate,fleming1996surrogate}. A higher diet-quality score, a favourable change in a blood marker and a reduction in disease incidence have different observation requirements.

There is a practical comparison. The PREDICT study measured postprandial responses in 1,002 participants in clinical and home settings~\citep{berry2020predict}. A meal and the measured response to that meal can be linked at the time scale of the scientific question. The CoDiet endpoint panel instead provides information about accumulated change. The proper ambition for a particular assay depends on its kinetics, the schedule and the credibility of the proposed link to disease. Lumping these outcomes into a generic latent state of health obscures the very distinction a recommendation engine must respect.

\section{What Horizon Europe should have required}\label{sec:conclusion}

The decisive error occurred before the first graph was fitted. The programme had committed itself to learning how dietary changes affect health without showing how the observations would distinguish the effects of competing changes. The sample-size calculation addressed a single correlation. The common assay schedule supported one change vector per paired participant. The proposed dynamics required information about the path between those panels. All three facts were available at the design stage.

The consequences can be read off the December 2024 reports. The causal-discovery example contained no clinical endpoint. Some of its most persuasive arrows joined variables related by definition. The work on personalised interventions had moved to prediction in an external study with little variation in the assigned diet. These were precisely the circumstances in which an independent reviewer should have insisted on a decision. Either the consortium could specify a dietary contrast identifiable with the data it would obtain, or it should redesign the study or formally narrow the claim. Further work on optimisation could proceed on its own scientific merits.

\subsection{A test for a publicly funded causal claim}

The Horizon Europe topic under which CoDiet was funded called for cohort research, hypothesis-driven and well-controlled intervention studies and evidence on physiological responses~\citep[pp.~214--217]{ec2022farm}. The general award criteria already covered the soundness of the methodology, including models and assumptions, and the assessment of risks~\citep[Annex~D, p.~18]{ec2021award}. A general model grant agreement provides for periodic reporting and project reviews~\citep[Arts.~21 and 25.1.2]{ec2026model}. These are opportunities for scientific scrutiny. I propose four changes to the scientific review process. The administrative status of CoDiet under its signed agreement falls outside this review.

\paragraph{At selection, ask for one worked example.}
Require the applicants to take their most consequential causal claim from a physical intervention to an observable contrast. They should specify the comparator, population, time horizon, outcome and decision that will change. Then ask for a rival explanation that fits the proposed measurements and implies a different decision. A schedule that cannot separate the rivals needs a justified restriction, an added observation or a different claim. The breakfast example in Section~\ref{sec:intro} would have exposed the difficulty at the cost of a few pages of analysis.

\paragraph{Before the collection schedule is fixed, examine the information budget.}
Put the number of independent people, the expected number of usable pairs, the role of each assay and the number of parameters on the same page. Require a power or precision calculation for the actual contrast after anticipated attrition and multiplicity. For a dynamic claim, ask which observation identifies the proposed response time. If a second randomised onset time resolves the issue, compare its cost with that of extending the molecular panel. This is the point at which a review can still improve the experiment.

\paragraph{At review, record the fate of each objective.}
A reviewer independent of method development should trace at least one published or delivered result back to each major scientific objective. In this case the reviewer could have asked which nodes in the 16-variable graph corresponded to the intended clinical responses and which NutriTech observations distinguished alternative actions. Both questions have definite answers. An objection that changes the interpretation of a result should receive a written technical response, a named decision maker and a record of the action taken. This protects investigators who raise problems and makes the scientific reasoning available to their successors.

\paragraph{At closure, publish the changes of question.}
Report separately the evidence for accurate exposure measurement, prediction under a given regimen, the effect of changing that regimen, and the effect of assigning an advice programme. For each original objective, link to the evidence or record why it was abandoned, changed or left unresolved. A project that discovers a fundamental limit of its own design and publishes that finding has produced valuable knowledge. Counting a prediction study as fulfilment of an intervention objective conceals the limit and invites the next consortium to repeat the mistake.

Horizon Europe should accept the risk that a well-designed study will yield a null effect. It should be much less tolerant of a design that leaves the promised effect undefined. By 28 December 2026 CoDiet had produced substantial infrastructure and a programme for evaluating personalised advice. Its public record still lacked an identified dietary intervention effect from the observational pilot. The most important lesson for the next award is elementary. Before funding a system to decide what someone should eat, require its designers to show how their observations could tell them that one choice would work better than another.

\backmatter
\section*{Statements and declarations}

\subsection*{Funding}
The author's work on CoDiet received funding from the European Union's Horizon Europe research and innovation programme under grant agreement No.~101084642. 

\subsection*{Author contribution and competing interests}
Vyacheslav Kungurtsev is the sole author. He developed the critique and the conceptual approach. His participation in CoDiet, disagreements concerning its methods and departure are disclosed in Section~\ref{sec:intro}. These professional interests bear directly on the interpretation of this retrospective.

\subsection*{Data, code and ethics}
The analysis used public documents, the author's account of his involvement and synthetic observations. It involved no new recruitment or access to individual clinical records. The accompanying archive contains the dated searches and screening decisions, Python source, simulation settings, replication results and files for regenerating the tables and figures. The cited reports identify the sources for every project example.

\subsection*{Use of generative AI}
OpenAI's ChatGPT assisted with locating and checking sources, drafting and editing the manuscript, writing and running the Python experiments and preparing the figures. The author assumes responsibility for the scientific interpretation and the manuscript.

\bibliography{references}

\begin{thebibliography}{}
\renewcommand{\doi}[1]{\url{https://doi.org/#1}}
\bibcommenthead

\bibitem [\protect \citeauthoryear {%
Aiello%
, Toffanin%
, Magni%
\BCBL {}\ \BBA {} {De Nicolao}%
}{%
Aiello%
\ \protect \BOthers {.}}{%
{\protect \APACyear {2022}}%
}]{%
aiello2022meals}
\APACinsertmetastar {%
aiello2022meals}%
\begin{APACrefauthors}%
Aiello, E.M.%
, Toffanin, C.%
, Magni, L.%
\BCBL {} {De Nicolao}, G.%
\end{APACrefauthors}%
\unskip\
\newblock
\APACrefYearMonthDay{2022}{}{}.
\newblock
{\BBOQ}\APACrefatitle {Model-based identification of eating behavioral patterns
  in populations with type 1 diabetes} {Model-based identification of eating
  behavioral patterns in populations with type 1 diabetes}.{\BBCQ}
\newblock
\APACjournalVolNumPages{Control Engineering Practice}{123}{}{105128,}
\newblock
\begin{APACrefDOI} \doi{10.1016/j.conengprac.2022.105128} \end{APACrefDOI}
\newblock

\newblock

\PrintBackRefs{\CurrentBib}

\bibitem [\protect \citeauthoryear {%
Argelaguet%
\ \protect \BOthers {.}}{%
Argelaguet%
\ \protect \BOthers {.}}{%
{\protect \APACyear {2018}}%
}]{%
argelaguet2018mofa}
\APACinsertmetastar {%
argelaguet2018mofa}%
\begin{APACrefauthors}%
Argelaguet, R.%
, Velten, B.%
, Arnol, D.%
, Dietrich, S.%
, Zenz, T.%
, Marioni, J.C.%
\BDBL {}Stegle, O.%
\end{APACrefauthors}%
\unskip\
\newblock
\APACrefYearMonthDay{2018}{}{}.
\newblock
{\BBOQ}\APACrefatitle {{Multi-Omics Factor Analysis}---a framework for
  unsupervised integration of multi-omics data sets} {{Multi-Omics Factor
  Analysis}---a framework for unsupervised integration of multi-omics data
  sets}.{\BBCQ}
\newblock
\APACjournalVolNumPages{Molecular Systems Biology}{14}{6}{e8124,}
\newblock
\begin{APACrefDOI} \doi{10.15252/msb.20178124} \end{APACrefDOI}
\newblock

\newblock

\PrintBackRefs{\CurrentBib}

\bibitem [\protect \citeauthoryear {%
{Aristotle University of Thessaloniki Press Office}%
}{%
{Aristotle University of Thessaloniki Press Office}%
}{%
{\protect \APACyear {2026}}%
}]{%
codiet_auth2026}
\APACinsertmetastar {%
codiet_auth2026}%
\begin{APACrefauthors}%
{Aristotle University of Thessaloniki Press Office}%
\end{APACrefauthors}%
\unskip\
\newblock
\APACrefYearMonthDay{2026}{{\APACmonth{01}}}{}.
\newblock
\APACrefbtitle {{CoDIET}: Addressing Metabolic Diseases through the Use of
  Artificial Intelligence---Call for Citizens to Participate in the Study.}
  {{CoDIET}: Addressing metabolic diseases through the use of artificial
  intelligence---call for citizens to participate in the study.}
\newblock
\begin{APACrefURL} {https://www.auth.gr/wp-content/uploads/ANNOUNCEMENT-11.pdf}
  \end{APACrefURL}
\newblock
\APACrefnote{28 January 2026}
\PrintBackRefs{\CurrentBib}

\bibitem [\protect \citeauthoryear {%
Bareinboim%
\ \BBA {} Pearl%
}{%
Bareinboim%
\ \BBA {} Pearl%
}{%
{\protect \APACyear {2016}}%
}]{%
bareinboim2016fusion}
\APACinsertmetastar {%
bareinboim2016fusion}%
\begin{APACrefauthors}%
Bareinboim, E.%
\BCBT {}\ \BBA {} Pearl, J.%
\end{APACrefauthors}%
\unskip\
\newblock
\APACrefYearMonthDay{2016}{}{}.
\newblock
{\BBOQ}\APACrefatitle {Causal Inference and the Data-Fusion Problem} {Causal
  inference and the data-fusion problem}.{\BBCQ}
\newblock
\APACjournalVolNumPages{Proceedings of the National Academy of
  Sciences}{113}{27}{7345--7352,}
\newblock
\begin{APACrefDOI} \doi{10.1073/pnas.1510507113} \end{APACrefDOI}
\newblock

\newblock

\PrintBackRefs{\CurrentBib}

\bibitem [\protect \citeauthoryear {%
Benjamini%
\ \BBA {} Hochberg%
}{%
Benjamini%
\ \BBA {} Hochberg%
}{%
{\protect \APACyear {1995}}%
}]{%
bh1995}
\APACinsertmetastar {%
bh1995}%
\begin{APACrefauthors}%
Benjamini, Y.%
\BCBT {}\ \BBA {} Hochberg, Y.%
\end{APACrefauthors}%
\unskip\
\newblock
\APACrefYearMonthDay{1995}{}{}.
\newblock
{\BBOQ}\APACrefatitle {Controlling the false discovery rate: A practical and
  powerful approach to multiple testing} {Controlling the false discovery rate:
  A practical and powerful approach to multiple testing}.{\BBCQ}
\newblock
\APACjournalVolNumPages{Journal of the Royal Statistical Society: Series B
  (Methodological)}{57}{1}{289--300,}
\newblock
\begin{APACrefDOI} \doi{10.1111/j.2517-6161.1995.tb02031.x} \end{APACrefDOI}
\newblock

\newblock

\PrintBackRefs{\CurrentBib}

\bibitem [\protect \citeauthoryear {%
Berry%
\ \protect \BOthers {.}}{%
Berry%
\ \protect \BOthers {.}}{%
{\protect \APACyear {2020}}%
}]{%
berry2020predict}
\APACinsertmetastar {%
berry2020predict}%
\begin{APACrefauthors}%
Berry, S.E.%
, Valdes, A.M.%
, Drew, D.A.%
, Asnicar, F.%
, Mazidi, M.%
, Wolf, J.%
\BDBL {}Spector, T.D.%
\end{APACrefauthors}%
\unskip\
\newblock
\APACrefYearMonthDay{2020}{}{}.
\newblock
{\BBOQ}\APACrefatitle {Human Postprandial Responses to Food and Potential for
  Precision Nutrition} {Human postprandial responses to food and potential for
  precision nutrition}.{\BBCQ}
\newblock
\APACjournalVolNumPages{Nature Medicine}{26}{}{964--973,}
\newblock
\begin{APACrefDOI} \doi{10.1038/s41591-020-0934-0} \end{APACrefDOI}
\newblock

\newblock

\PrintBackRefs{\CurrentBib}

\bibitem [\protect \citeauthoryear {%
Chickering%
, Heckerman%
\BCBL {}\ \BBA {} Meek%
}{%
Chickering%
\ \protect \BOthers {.}}{%
{\protect \APACyear {2004}}%
}]{%
chickering2004large}
\APACinsertmetastar {%
chickering2004large}%
\begin{APACrefauthors}%
Chickering, D.M.%
, Heckerman, D.%
\BCBL {} Meek, C.%
\end{APACrefauthors}%
\unskip\
\newblock
\APACrefYearMonthDay{2004}{}{}.
\newblock
{\BBOQ}\APACrefatitle {Large-Sample Learning of {Bayesian} Networks is
  {NP}-Hard} {Large-sample learning of {Bayesian} networks is
  {NP}-hard}.{\BBCQ}
\newblock
\APACjournalVolNumPages{Journal of Machine Learning Research}{5}{}{1287--1330,}
\newblock
\begin{APACrefURL} {https://jmlr.org/papers/v5/chickering04a.html}
  \end{APACrefURL}
\newblock

\newblock

\PrintBackRefs{\CurrentBib}

\bibitem [\protect \citeauthoryear {%
{CoDiet Consortium}%
}{%
{CoDiet Consortium}%
}{%
{\protect \APACyear {2024}}%
}]{%
codiet_dmp}
\APACinsertmetastar {%
codiet_dmp}%
\begin{APACrefauthors}%
{CoDiet Consortium}%
\end{APACrefauthors}%
\unskip\
\newblock
\APACrefYearMonthDay{2024}{}{}.
\newblock
\APACrefbtitle {D3.3 Data Management Plan Update {RP1}} {D3.3 data management
  plan update {RP1}}\ \APACbVolEdTR{}{\BTR{}}.
\newblock
\APACaddressInstitution{}{CoDiet, Horizon Europe Grant 101084642}.
\newblock
\begin{APACrefURL}
  {https://www.codiet.eu/wp-content/uploads/2024/11/D3.3_DMP_update_RP1_CoDiet.pdf}
  \end{APACrefURL}
\newblock
\APACrefnote{Public deliverable}
\PrintBackRefs{\CurrentBib}

\bibitem [\protect \citeauthoryear {%
{Czech Technical University}%
}{%
{Czech Technical University}%
}{%
{\protect \APACyear {2024}}%
{\protect \APACexlab {{\protect \BCnt {1}}}}}]{%
d34}
\APACinsertmetastar {%
d34}%
\begin{APACrefauthors}%
{Czech Technical University}%
\end{APACrefauthors}%
\unskip\
\newblock
\APACrefYearMonthDay{2024{\protect \BCnt {1}}}{}{}.
\newblock
\APACrefbtitle {{D3.4} A preliminary report on causal discovery with
  irregularly sampled time-series} {{D3.4} a preliminary report on causal
  discovery with irregularly sampled time-series}\ \APACbVolEdTR{}{\BTR{}}.
\newblock
\APACaddressInstitution{}{CoDiet, Horizon Europe grant 101084642}.
\newblock
\begin{APACrefURL}
  {https://ec.europa.eu/research/participants/documents/downloadPublic?appId=PPGMS&documentIds=080166e516b7158d}
  \end{APACrefURL}
\newblock
\APACrefnote{Version 1.0, 31 December 2024. {Ares}(2024)9284286}
\PrintBackRefs{\CurrentBib}

\bibitem [\protect \citeauthoryear {%
{Czech Technical University}%
}{%
{Czech Technical University}%
}{%
{\protect \APACyear {2024}}%
{\protect \APACexlab {{\protect \BCnt {2}}}}}]{%
d41}
\APACinsertmetastar {%
d41}%
\begin{APACrefauthors}%
{Czech Technical University}%
\end{APACrefauthors}%
\unskip\
\newblock
\APACrefYearMonthDay{2024{\protect \BCnt {2}}}{}{}.
\newblock
\APACrefbtitle {{D4.1} Legal and ethical aspects of personalised nutrition}
  {{D4.1} legal and ethical aspects of personalised nutrition}\
  \APACbVolEdTR{}{\BTR{}}.
\newblock
\APACaddressInstitution{}{CoDiet, Horizon Europe grant 101084642}.
\newblock
\begin{APACrefURL}
  {https://www.codiet.eu/wp-content/uploads/2024/11/CoDiet_D4.1complete-30Oct2024.pdf}
  \end{APACrefURL}
\newblock
\APACrefnote{Version 1.1, 6 October 2024}
\PrintBackRefs{\CurrentBib}

\bibitem [\protect \citeauthoryear {%
{Czech Technical University}%
}{%
{Czech Technical University}%
}{%
{\protect \APACyear {2024}}%
{\protect \APACexlab {{\protect \BCnt {3}}}}}]{%
codiet_d42}
\APACinsertmetastar {%
codiet_d42}%
\begin{APACrefauthors}%
{Czech Technical University}%
\end{APACrefauthors}%
\unskip\
\newblock
\APACrefYearMonthDay{2024{\protect \BCnt {3}}}{}{}.
\newblock
\APACrefbtitle {D4.2 Extending Probabilistic Graphical Models towards Time
  Series} {D4.2 extending probabilistic graphical models towards time series}\
  \APACbVolEdTR{}{\BTR{}}.
\newblock
\APACaddressInstitution{}{CoDiet, Horizon Europe Grant 101084642}.
\newblock
\begin{APACrefURL}
  {https://www.codiet.eu/wp-content/uploads/2024/11/CoDiet_D4.2_complete_oct24_compressed.pdf}
  \end{APACrefURL}
\newblock
\APACrefnote{Version 1.1, cover dated 6 October 2024, document history records
  submission 10 October 2024}
\PrintBackRefs{\CurrentBib}

\bibitem [\protect \citeauthoryear {%
Dong%
, Chen%
\BCBL {}\ \BBA {} Dong%
}{%
Dong%
\ \protect \BOthers {.}}{%
{\protect \APACyear {2019}}%
}]{%
dong2019genetic}
\APACinsertmetastar {%
dong2019genetic}%
\begin{APACrefauthors}%
Dong, C.%
, Chen, X\BHBI Y.%
\BCBL {} Dong, C\BHBI Y.%
\end{APACrefauthors}%
\unskip\
\newblock
\APACrefYearMonthDay{2019}{}{}.
\newblock
{\BBOQ}\APACrefatitle {Discerning functional connections in the pulsed neural
  networks with the dynamic {Bayesian} network structure search method based on
  a genetic algorithm} {Discerning functional connections in the pulsed neural
  networks with the dynamic {Bayesian} network structure search method based on
  a genetic algorithm}.{\BBCQ}
\newblock
\APACjournalVolNumPages{Journal of Computational Biology}{26}{11}{1243--1252,}
\newblock
\begin{APACrefDOI} \doi{10.1089/cmb.2019.0147} \end{APACrefDOI}
\newblock

\newblock

\PrintBackRefs{\CurrentBib}

\bibitem [\protect \citeauthoryear {%
{Duke University}%
}{%
{Duke University}%
}{%
{\protect \APACyear {{\protect \bibnodate {}}}}%
}]{%
dukebanjo}
\APACinsertmetastar {%
dukebanjo}%
\begin{APACrefauthors}%
{Duke University}%
\end{APACrefauthors}%
\unskip\
\newblock
\APACrefYearMonthDay{{\protect \bibnodate {}}}{}{}.
\newblock
\APACrefbtitle {{Banjo}: {Bayesian Network Inference with Java Objects}.}
  {{Banjo}: {Bayesian Network Inference with Java Objects}.}
\newblock
\APAChowpublished {Department of Computer Science, project documentation}.
\newblock
\begin{APACrefURL} {https://users.cs.duke.edu/~amink/software/banjo/}
  \end{APACrefURL}
\PrintBackRefs{\CurrentBib}

\bibitem [\protect \citeauthoryear {%
{Ecology Letters}%
}{%
{Ecology Letters}%
}{%
{\protect \APACyear {2025}}%
}]{%
grace2025correction}
\APACinsertmetastar {%
grace2025correction}%
\begin{APACrefauthors}%
{Ecology Letters}%
\end{APACrefauthors}%
\unskip\
\newblock
\APACrefYearMonthDay{2025}{}{}.
\newblock
{\BBOQ}\APACrefatitle {Correction to ``Causal Effects Versus Causal Mechanisms:
  Two Traditions With Different Requirements and Contributions Towards Causal
  Understanding''} {Correction to ``causal effects versus causal mechanisms:
  Two traditions with different requirements and contributions towards causal
  understanding''}.{\BBCQ}
\newblock
\APACjournalVolNumPages{Ecology Letters}{28}{8}{e70172,}
\newblock
\begin{APACrefDOI} \doi{10.1111/ele.70172} \end{APACrefDOI}
\newblock

\newblock

\PrintBackRefs{\CurrentBib}

\bibitem [\protect \citeauthoryear {%
Efron%
}{%
Efron%
}{%
{\protect \APACyear {2004}}%
}]{%
efron2004}
\APACinsertmetastar {%
efron2004}%
\begin{APACrefauthors}%
Efron, B.%
\end{APACrefauthors}%
\unskip\
\newblock
\APACrefYearMonthDay{2004}{}{}.
\newblock
{\BBOQ}\APACrefatitle {The estimation of prediction error: Covariance penalties
  and cross-validation} {The estimation of prediction error: Covariance
  penalties and cross-validation}.{\BBCQ}
\newblock
\APACjournalVolNumPages{Journal of the American Statistical
  Association}{99}{467}{619--632,}
\newblock
\begin{APACrefDOI} \doi{10.1198/016214504000000692} \end{APACrefDOI}
\newblock

\newblock

\PrintBackRefs{\CurrentBib}

\bibitem [\protect \citeauthoryear {%
{European Commission}%
}{%
{European Commission}%
}{%
{\protect \APACyear {2021}}%
}]{%
ec2021award}
\APACinsertmetastar {%
ec2021award}%
\begin{APACrefauthors}%
{European Commission}%
\end{APACrefauthors}%
\unskip\
\newblock
\APACrefYearMonthDay{2021}{}{}.
\newblock
\APACrefbtitle {{Horizon Europe} Work Programme 2021--2022. 13. General
  Annexes.} {{Horizon Europe} work programme 2021--2022. 13. general annexes.}
\newblock
\begin{APACrefURL}
  {https://marie-sklodowska-curie-actions.ec.europa.eu/sites/default/files/2021-06/wp-13-general-annexes_horizon-2021-2022_en.pdf}
  \end{APACrefURL}
\newblock
\APACrefnote{Decision C(2021)1940 of 31 March 2021, Annex D, p.~18}
\PrintBackRefs{\CurrentBib}

\bibitem [\protect \citeauthoryear {%
{European Commission}%
}{%
{European Commission}%
}{%
{\protect \APACyear {2022}}%
}]{%
ec2022farm}
\APACinsertmetastar {%
ec2022farm}%
\begin{APACrefauthors}%
{European Commission}%
\end{APACrefauthors}%
\unskip\
\newblock
\APACrefYearMonthDay{2022}{}{}.
\newblock
\APACrefbtitle {{Horizon Europe} Work Programme 2021--2022. 9. Food,
  Bioeconomy, Natural Resources, Agriculture and Environment.} {{Horizon
  Europe} work programme 2021--2022. 9. food, bioeconomy, natural resources,
  agriculture and environment.}
\newblock
\begin{APACrefURL}
  {https://ec.europa.eu/info/funding-tenders/opportunities/docs/2021-2027/horizon/wp-call/2021-2022/wp-9-food-bioeconomy-natural-resources-agriculture-and-environment_horizon-2021-2022_en.pdf}
  \end{APACrefURL}
\newblock
\APACrefnote{Decision C(2022)2975 of 10 May 2022, topic
  {HORIZON-CL6-2022-FARM2FORK-01-10}, pp.~214--217}
\PrintBackRefs{\CurrentBib}

\bibitem [\protect \citeauthoryear {%
{European Commission}%
}{%
{European Commission}%
}{%
{\protect \APACyear {2026}}%
{\protect \APACexlab {{\protect \BCnt {1}}}}}]{%
codiet_cordis}
\APACinsertmetastar {%
codiet_cordis}%
\begin{APACrefauthors}%
{European Commission}%
\end{APACrefauthors}%
\unskip\
\newblock
\APACrefYearMonthDay{2026{\protect \BCnt {1}}}{}{}.
\newblock
\APACrefbtitle {{CoDiet}: Project Fact Sheet, Grant Agreement 101084642.}
  {{CoDiet}: Project fact sheet, grant agreement 101084642.}
\newblock
\APACrefnote{{CORDIS}, accessed 28 December 2026}
\PrintBackRefs{\CurrentBib}

\bibitem [\protect \citeauthoryear {%
{European Commission}%
}{%
{European Commission}%
}{%
{\protect \APACyear {2026}}%
{\protect \APACexlab {{\protect \BCnt {2}}}}}]{%
cordisresults}
\APACinsertmetastar {%
cordisresults}%
\begin{APACrefauthors}%
{European Commission}%
\end{APACrefauthors}%
\unskip\
\newblock
\APACrefYearMonthDay{2026{\protect \BCnt {2}}}{}{}.
\newblock
\APACrefbtitle {{CoDiet} results and publications, grant 101084642.} {{CoDiet}
  results and publications, grant 101084642.}
\newblock
\begin{APACrefURL} {https://cordis.europa.eu/project/id/101084642/results}
  \end{APACrefURL}
\newblock
\APACrefnote{{CORDIS}, updated 15 December 2026}
\PrintBackRefs{\CurrentBib}

\bibitem [\protect \citeauthoryear {%
{European Commission}%
}{%
{European Commission}%
}{%
{\protect \APACyear {2026}}%
{\protect \APACexlab {{\protect \BCnt {3}}}}}]{%
ec2026model}
\APACinsertmetastar {%
ec2026model}%
\begin{APACrefauthors}%
{European Commission}%
\end{APACrefauthors}%
\unskip\
\newblock
\APACrefYearMonthDay{2026{\protect \BCnt {3}}}{}{}.
\newblock
\APACrefbtitle {{Horizon Europe} and {Euratom} general model grant agreement.}
  {{Horizon Europe} and {Euratom} general model grant agreement.}
\newblock
\begin{APACrefURL}
  {https://ec.europa.eu/info/funding-tenders/opportunities/docs/2021-2027/common/agr-contr/general-mga_horizon-euratom_en.pdf}
  \end{APACrefURL}
\newblock
\APACrefnote{{HE MGA} Multi \& Mono, v1.2, 1 June 2026, articles 21 and 25.1.2}
\PrintBackRefs{\CurrentBib}

\bibitem [\protect \citeauthoryear {%
{European Commission}%
}{%
{European Commission}%
}{%
{\protect \APACyear {2026}}%
{\protect \APACexlab {{\protect \BCnt {4}}}}}]{%
codiet_reporting}
\APACinsertmetastar {%
codiet_reporting}%
\begin{APACrefauthors}%
{European Commission}%
\end{APACrefauthors}%
\unskip\
\newblock
\APACrefYearMonthDay{2026{\protect \BCnt {4}}}{}{}.
\newblock
\APACrefbtitle {Periodic Reporting for Period 2---{CoDiet}.} {Periodic
  reporting for period 2---{CoDiet}.}
\newblock
\begin{APACrefURL} {https://cordis.europa.eu/project/id/101084642/reporting}
  \end{APACrefURL}
\newblock
\APACrefnote{Reporting period 1 July 2024--31 December 2025, updated 25 August
  2026}
\PrintBackRefs{\CurrentBib}

\bibitem [\protect \citeauthoryear {%
Fleming%
\ \BBA {} DeMets%
}{%
Fleming%
\ \BBA {} DeMets%
}{%
{\protect \APACyear {1996}}%
}]{%
fleming1996surrogate}
\APACinsertmetastar {%
fleming1996surrogate}%
\begin{APACrefauthors}%
Fleming, T.R.%
\BCBT {}\ \BBA {} DeMets, D.L.%
\end{APACrefauthors}%
\unskip\
\newblock
\APACrefYearMonthDay{1996}{}{}.
\newblock
{\BBOQ}\APACrefatitle {Surrogate End Points in Clinical Trials: Are We Being
  Misled?} {Surrogate end points in clinical trials: Are we being
  misled?}{\BBCQ}
\newblock
\APACjournalVolNumPages{Annals of Internal Medicine}{125}{7}{605--613,}
\newblock
\begin{APACrefDOI} \doi{10.7326/0003-4819-125-7-199610010-00011}
  \end{APACrefDOI}
\newblock

\newblock

\PrintBackRefs{\CurrentBib}

\bibitem [\protect \citeauthoryear {%
Freedman%
\ \protect \BOthers {.}}{%
Freedman%
\ \protect \BOthers {.}}{%
{\protect \APACyear {2014}}%
}]{%
freedman2014diet}
\APACinsertmetastar {%
freedman2014diet}%
\begin{APACrefauthors}%
Freedman, L.S.%
, Commins, J.M.%
, Moler, J.E.%
, Arab, L.%
, Baer, D.J.%
, Kipnis, V.%
\BDBL {}Willett, W.%
\end{APACrefauthors}%
\unskip\
\newblock
\APACrefYearMonthDay{2014}{}{}.
\newblock
{\BBOQ}\APACrefatitle {Pooled Results from 5 Validation Studies of Dietary
  Self-Report Instruments Using Recovery Biomarkers for Energy and Protein
  Intake} {Pooled results from 5 validation studies of dietary self-report
  instruments using recovery biomarkers for energy and protein intake}.{\BBCQ}
\newblock
\APACjournalVolNumPages{American Journal of Epidemiology}{180}{2}{172--188,}
\newblock
\begin{APACrefDOI} \doi{10.1093/aje/kwu116} \end{APACrefDOI}
\newblock

\newblock

\PrintBackRefs{\CurrentBib}

\bibitem [\protect \citeauthoryear {%
Friedman%
\ \BBA {} Koller%
}{%
Friedman%
\ \BBA {} Koller%
}{%
{\protect \APACyear {2003}}%
}]{%
friedman2003bayesian}
\APACinsertmetastar {%
friedman2003bayesian}%
\begin{APACrefauthors}%
Friedman, N.%
\BCBT {}\ \BBA {} Koller, D.%
\end{APACrefauthors}%
\unskip\
\newblock
\APACrefYearMonthDay{2003}{}{}.
\newblock
{\BBOQ}\APACrefatitle {Being {Bayesian} About Network Structure: A {Bayesian}
  Approach to Structure Discovery in {Bayesian} Networks} {Being {Bayesian}
  about network structure: A {Bayesian} approach to structure discovery in
  {Bayesian} networks}.{\BBCQ}
\newblock
\APACjournalVolNumPages{Machine Learning}{50}{1--2}{95--125,}
\newblock
\begin{APACrefDOI} \doi{10.1023/A:1020249912095} \end{APACrefDOI}
\newblock

\newblock

\PrintBackRefs{\CurrentBib}

\bibitem [\protect \citeauthoryear {%
Garcia-Urtiaga%
\ \protect \BOthers {.}}{%
Garcia-Urtiaga%
\ \protect \BOthers {.}}{%
{\protect \APACyear {2025}}%
}]{%
garcia2025dbs}
\APACinsertmetastar {%
garcia2025dbs}%
\begin{APACrefauthors}%
Garcia-Urtiaga, L.%
, Cano, A.%
, Caro, M.%
, Pagaldai, J.%
, Amezaga, J.%
, Tueros, I.%
\BCBL {} Arranz, S.%
\end{APACrefauthors}%
\unskip\
\newblock
\APACrefYearMonthDay{2025}{}{}.
\newblock
{\BBOQ}\APACrefatitle {Dried Blood Spot Technique for Dietary Fat Assessment in
  a Human Nutritional Intervention Focused on Oily Fish Intake} {Dried blood
  spot technique for dietary fat assessment in a human nutritional intervention
  focused on oily fish intake}.{\BBCQ}
\newblock
\APACjournalVolNumPages{Nutrition \& Metabolism}{22}{}{89,}
\newblock
\begin{APACrefDOI} \doi{10.1186/s12986-025-00983-4} \end{APACrefDOI}
\newblock

\newblock

\PrintBackRefs{\CurrentBib}

\bibitem [\protect \citeauthoryear {%
Garcia-Urtiaga%
\ \protect \BOthers {.}}{%
Garcia-Urtiaga%
\ \protect \BOthers {.}}{%
{\protect \APACyear {2026}}%
}]{%
garcia2026dbs}
\APACinsertmetastar {%
garcia2026dbs}%
\begin{APACrefauthors}%
Garcia-Urtiaga, L.%
, Pagaldai, J.%
, Dagbasi, A.%
, Frost, G.%
, Ortega-Azor{\'i}n, C.%
, Fern{\'a}ndez-Carri{\'o}n, R.%
\BDBL {}Arranz, S.%
\end{APACrefauthors}%
\unskip\
\newblock
\APACrefYearMonthDay{2026}{}{}.
\newblock
{\BBOQ}\APACrefatitle {Dried Blood Spot-Derived Fatty Acid Profiles Enable
  Data-Driven Inference of Cardiovascular Risk and Dietary Patterns in the
  {CoDiet} Multicentre Cohort} {Dried blood spot-derived fatty acid profiles
  enable data-driven inference of cardiovascular risk and dietary patterns in
  the {CoDiet} multicentre cohort}.{\BBCQ}
\newblock
\APACjournalVolNumPages{Artificial Intelligence Chemistry}{4}{2}{100138,}
\newblock
\begin{APACrefDOI} \doi{10.1016/j.aichem.2026.100138} \end{APACrefDOI}
\newblock

\newblock

\PrintBackRefs{\CurrentBib}

\bibitem [\protect \citeauthoryear {%
Gil-Redondo%
\ \protect \BOthers {.}}{%
Gil-Redondo%
\ \protect \BOthers {.}}{%
{\protect \APACyear {2026}}%
}]{%
gil2026}
\APACinsertmetastar {%
gil2026}%
\begin{APACrefauthors}%
Gil-Redondo, R.%
, Conde, R.%
, de Diego, {\'A}.%
, Fern{\'a}ndez-Carri{\'o}n, R.%
, Ortega-Azor{\'i}n, C.%
, Rossiou, D.%
\BDBL {}Millet, O.%
\end{APACrefauthors}%
\unskip\
\newblock
\APACrefYearMonthDay{2026}{}{}.
\newblock
{\BBOQ}\APACrefatitle {Point-of-care metabolomics: Concordance of benchtop and
  high-field {NMR} for non-invasive physiological profiling} {Point-of-care
  metabolomics: Concordance of benchtop and high-field {NMR} for non-invasive
  physiological profiling}.{\BBCQ}
\newblock
\APACjournalVolNumPages{Journal of Magnetic Resonance}{391}{}{108162,}
\newblock
\begin{APACrefDOI} \doi{10.1016/j.jmr.2026.108162} \end{APACrefDOI}
\newblock

\newblock

\PrintBackRefs{\CurrentBib}

\bibitem [\protect \citeauthoryear {%
Gong%
, Zhang%
, Sch{\"o}lkopf%
, Tao%
\BCBL {}\ \BBA {} Geiger%
}{%
Gong%
\ \protect \BOthers {.}}{%
{\protect \APACyear {2015}}%
}]{%
gong2015subsampled}
\APACinsertmetastar {%
gong2015subsampled}%
\begin{APACrefauthors}%
Gong, M.%
, Zhang, K.%
, Sch{\"o}lkopf, B.%
, Tao, D.%
\BCBL {} Geiger, P.%
\end{APACrefauthors}%
\unskip\
\newblock
\APACrefYearMonthDay{2015}{}{}.
\newblock
{\BBOQ}\APACrefatitle {Discovering Temporal Causal Relations from Subsampled
  Data} {Discovering temporal causal relations from subsampled data}.{\BBCQ}
\newblock
 \APACrefbtitle {Proceedings of the 32nd International Conference on Machine
  Learning} {Proceedings of the 32nd international conference on machine
  learning}\ (\BVOL~37, \BPGS\ 1898--1906).
\newblock
\begin{APACrefURL} {https://proceedings.mlr.press/v37/gongb15.html}
  \end{APACrefURL}
\PrintBackRefs{\CurrentBib}

\bibitem [\protect \citeauthoryear {%
Grace%
\ \protect \BOthers {.}}{%
Grace%
\ \protect \BOthers {.}}{%
{\protect \APACyear {2025}}%
}]{%
grace2025mechanisms}
\APACinsertmetastar {%
grace2025mechanisms}%
\begin{APACrefauthors}%
Grace, J.B.%
, Huntington-Klein, N.%
, Schweiger, E.W.%
, Martinez, M.%
, Osland, M.J.%
, Feher, L.C.%
\BDBL {}Thorne, K.M.%
\end{APACrefauthors}%
\unskip\
\newblock
\APACrefYearMonthDay{2025}{}{}.
\newblock
{\BBOQ}\APACrefatitle {Causal Effects Versus Causal Mechanisms: Two Traditions
  With Different Requirements and Contributions Towards Causal Understanding}
  {Causal effects versus causal mechanisms: Two traditions with different
  requirements and contributions towards causal understanding}.{\BBCQ}
\newblock
\APACjournalVolNumPages{Ecology Letters}{28}{4}{e70029,}
\newblock
\begin{APACrefDOI} \doi{10.1111/ele.70029} \end{APACrefDOI}
\newblock

\newblock

\PrintBackRefs{\CurrentBib}

\bibitem [\protect \citeauthoryear {%
He%
, Ry{\v s}av{\'y}%
\BCBL {}\ \BBA {} Mare{\v c}ek%
}{%
He%
\ \protect \BOthers {.}}{%
{\protect \APACyear {2026}}%
}]{%
he2026}
\APACinsertmetastar {%
he2026}%
\begin{APACrefauthors}%
He, X.%
, Ry{\v s}av{\'y}, P.%
\BCBL {} Mare{\v c}ek, J.%
\end{APACrefauthors}%
\unskip\
\newblock
\APACrefYearMonthDay{2026}{}{}.
\newblock
{\BBOQ}\APACrefatitle {Causal learning in biomedical applications: {Krebs}
  cycle as a benchmark} {Causal learning in biomedical applications: {Krebs}
  cycle as a benchmark}.{\BBCQ}
\newblock
\APACjournalVolNumPages{F1000Research}{15}{}{2072,}
\newblock
\begin{APACrefDOI} \doi{10.12688/f1000research.168228.1} \end{APACrefDOI}
\newblock
\APACrefnote{17 December}
\newblock

\newblock

\PrintBackRefs{\CurrentBib}

\bibitem [\protect \citeauthoryear {%
Hern{\'a}n%
\ \BBA {} Robins%
}{%
Hern{\'a}n%
\ \BBA {} Robins%
}{%
{\protect \APACyear {2020}}%
}]{%
hernan2020whatif}
\APACinsertmetastar {%
hernan2020whatif}%
\begin{APACrefauthors}%
Hern{\'a}n, M.A.%
\BCBT {}\ \BBA {} Robins, J.M.%
\end{APACrefauthors}%
\unskip\
\newblock
\APACrefYear{2020}.
\newblock
\APACrefbtitle {Causal Inference: What If} {Causal inference: What if}.
\newblock
\APACaddressPublisher{}{Chapman \& Hall/CRC}.
\newblock
\begin{APACrefURL} {https://miguelhernan.org/whatifbook} \end{APACrefURL}
\PrintBackRefs{\CurrentBib}

\bibitem [\protect \citeauthoryear {%
M.~Hill%
\ \protect \BOthers {.}}{%
M.~Hill%
\ \protect \BOthers {.}}{%
{\protect \APACyear {2025}}%
}]{%
hill2025codiet}
\APACinsertmetastar {%
hill2025codiet}%
\begin{APACrefauthors}%
Hill, M.%
, Yuen, H.%
, Dagbasi, A.%
, Lu, B.%
, Fernandez-Carri{\'o}n, R.%
, Rubio~Solis, A.%
\BDBL {}{CoDiet Consortium}%
\end{APACrefauthors}%
\unskip\
\newblock
\APACrefYearMonthDay{2025}{}{}.
\newblock
{\BBOQ}\APACrefatitle {Using Wearable Camera Dietary Monitoring Technology to
  Explore Diet-Related Non-Communicable Disease in Volunteers at Risk of
  Cardiovascular Disease---the {CoDiet} Study Protocol} {Using wearable camera
  dietary monitoring technology to explore diet-related non-communicable
  disease in volunteers at risk of cardiovascular disease---the {CoDiet} study
  protocol}.{\BBCQ}
\newblock
\APACjournalVolNumPages{F1000Research}{14}{}{48,}
\newblock
\begin{APACrefDOI} \doi{10.12688/f1000research.156399.1} \end{APACrefDOI}
\newblock
\APACrefnote{Version 1}
\newblock

\newblock

\PrintBackRefs{\CurrentBib}

\bibitem [\protect \citeauthoryear {%
S.M.~Hill%
\ \protect \BOthers {.}}{%
S.M.~Hill%
\ \protect \BOthers {.}}{%
{\protect \APACyear {2012}}%
}]{%
hill2012network}
\APACinsertmetastar {%
hill2012network}%
\begin{APACrefauthors}%
Hill, S.M.%
, Lu, Y.%
, Molina, J.%
, Heiser, L.M.%
, Spellman, P.T.%
, Speed, T.P.%
\BDBL {}Mukherjee, S.%
\end{APACrefauthors}%
\unskip\
\newblock
\APACrefYearMonthDay{2012}{}{}.
\newblock
{\BBOQ}\APACrefatitle {{Bayesian} inference of signaling network topology in a
  cancer cell line} {{Bayesian} inference of signaling network topology in a
  cancer cell line}.{\BBCQ}
\newblock
\APACjournalVolNumPages{Bioinformatics}{28}{21}{2804--2810,}
\newblock
\begin{APACrefDOI} \doi{10.1093/bioinformatics/bts514} \end{APACrefDOI}
\newblock

\newblock

\PrintBackRefs{\CurrentBib}

\bibitem [\protect \citeauthoryear {%
Hyttinen%
, Plis%
, J{\"a}rvisalo%
, Eberhardt%
\BCBL {}\ \BBA {} Danks%
}{%
Hyttinen%
\ \protect \BOthers {.}}{%
{\protect \APACyear {2016}}%
}]{%
hyttinen2016subsampled}
\APACinsertmetastar {%
hyttinen2016subsampled}%
\begin{APACrefauthors}%
Hyttinen, A.%
, Plis, S.%
, J{\"a}rvisalo, M.%
, Eberhardt, F.%
\BCBL {} Danks, D.%
\end{APACrefauthors}%
\unskip\
\newblock
\APACrefYearMonthDay{2016}{}{}.
\newblock
{\BBOQ}\APACrefatitle {Causal Discovery from Subsampled Time Series Data by
  Constraint Optimization} {Causal discovery from subsampled time series data
  by constraint optimization}.{\BBCQ}
\newblock
 \APACrefbtitle {Proceedings of the Eighth International Conference on
  Probabilistic Graphical Models} {Proceedings of the eighth international
  conference on probabilistic graphical models}\ (\BVOL~52, \BPGS\ 216--227).
\newblock
\begin{APACrefURL} {https://proceedings.mlr.press/v52/hyttinen16.html}
  \end{APACrefURL}
\PrintBackRefs{\CurrentBib}

\bibitem [\protect \citeauthoryear {%
{ISRCTN Registry}%
}{%
{ISRCTN Registry}%
}{%
{\protect \APACyear {2025}}%
}]{%
codiet_val_registry}
\APACinsertmetastar {%
codiet_val_registry}%
\begin{APACrefauthors}%
{ISRCTN Registry}%
\end{APACrefauthors}%
\unskip\
\newblock
\APACrefYearMonthDay{2025}{}{}.
\newblock
\APACrefbtitle {Use of an Artificial Intelligence ({AI})-Driven Personalised
  Dietary Advice or a General Dietary Advice to Improve Food Intake.} {Use of
  an artificial intelligence ({AI})-driven personalised dietary advice or a
  general dietary advice to improve food intake.}
\newblock
\APACrefnote{CoDiet-Val, registered 15 October 2025}
\PrintBackRefs{\CurrentBib}

\bibitem [\protect \citeauthoryear {%
{ISRCTN Registry}%
}{%
{ISRCTN Registry}%
}{%
{\protect \APACyear {2026}}%
}]{%
codiet_pilot_registry}
\APACinsertmetastar {%
codiet_pilot_registry}%
\begin{APACrefauthors}%
{ISRCTN Registry}%
\end{APACrefauthors}%
\unskip\
\newblock
\APACrefYearMonthDay{2026}{}{}.
\newblock
\APACrefbtitle {Pilot Clinical Trial on Using Health and Dietary Monitoring
  Technologies to Prevent Diet-Related Diseases.} {Pilot clinical trial on
  using health and dietary monitoring technologies to prevent diet-related
  diseases.}
\newblock
\APACrefnote{Registered 24 October 2023, edited 23 January 2026}
\PrintBackRefs{\CurrentBib}

\bibitem [\protect \citeauthoryear {%
Kalisch%
\ \BBA {} B{\"u}hlmann%
}{%
Kalisch%
\ \BBA {} B{\"u}hlmann%
}{%
{\protect \APACyear {2007}}%
}]{%
kalisch2007pc}
\APACinsertmetastar {%
kalisch2007pc}%
\begin{APACrefauthors}%
Kalisch, M.%
\BCBT {}\ \BBA {} B{\"u}hlmann, P.%
\end{APACrefauthors}%
\unskip\
\newblock
\APACrefYearMonthDay{2007}{}{}.
\newblock
{\BBOQ}\APACrefatitle {Estimating High-Dimensional Directed Acyclic Graphs with
  the {PC}-Algorithm} {Estimating high-dimensional directed acyclic graphs with
  the {PC}-algorithm}.{\BBCQ}
\newblock
\APACjournalVolNumPages{Journal of Machine Learning Research}{8}{}{613--636,}
\newblock
\begin{APACrefURL} {https://jmlr.org/papers/v8/kalisch07a.html}
  \end{APACrefURL}
\newblock

\newblock

\PrintBackRefs{\CurrentBib}

\bibitem [\protect \citeauthoryear {%
Kungurtsev%
, Christov~Moore%
, {\v S}{\'i}r%
\BCBL {}\ \BBA {} Krutsk{\'y}%
}{%
Kungurtsev%
\ \protect \BOthers {.}}{%
{\protect \APACyear {2025}}%
}]{%
kungurtsev2025cause}
\APACinsertmetastar {%
kungurtsev2025cause}%
\begin{APACrefauthors}%
Kungurtsev, V.%
, Christov~Moore, L.%
, {\v S}{\'i}r, G.%
\BCBL {} Krutsk{\'y}, M.%
\end{APACrefauthors}%
\unskip\
\newblock
\APACrefYearMonthDay{2025}{}{}.
\newblock
\APACrefbtitle {``Cause'' is Mechanistic Narrative within Scientific Domains:
  An Ordinary Language Philosophical Critique of ``Causal Machine Learning''.}
  {``cause'' is mechanistic narrative within scientific domains: An ordinary
  language philosophical critique of ``causal machine learning''.}
\newblock
\APACrefnote{arXiv:2501.05844, version 4, 12 August 2026}
\PrintBackRefs{\CurrentBib}

\bibitem [\protect \citeauthoryear {%
Kungurtsev%
, Idlahcen%
, Ry{\v s}av{\'y}%
, Ryt{\'\i}{\v r}%
\BCBL {}\ \BBA {} Wodecki%
}{%
Kungurtsev%
, Idlahcen%
\BCBL {}\ \protect \BOthers {.}}{%
{\protect \APACyear {2024}}%
}]{%
kungurtsev2024dbn}
\APACinsertmetastar {%
kungurtsev2024dbn}%
\begin{APACrefauthors}%
Kungurtsev, V.%
, Idlahcen, F.%
, Ry{\v s}av{\'y}, P.%
, Ryt{\'\i}{\v r}, P.%
\BCBL {} Wodecki, A.%
\end{APACrefauthors}%
\unskip\
\newblock
\APACrefYearMonthDay{2024}{}{}.
\newblock
\APACrefbtitle {Learning {Dynamic Bayesian Networks} from Data: Foundations,
  First Principles and Numerical Comparisons.} {Learning {Dynamic Bayesian
  Networks} from data: Foundations, first principles and numerical
  comparisons.}
\newblock
\begin{APACrefURL} {https://arxiv.org/abs/2406.17585v2} \end{APACrefURL}
\newblock
\APACrefnote{arXiv:2406.17585v2, 30 August}
\PrintBackRefs{\CurrentBib}

\bibitem [\protect \citeauthoryear {%
Kungurtsev%
, Peng%
\BCBL {}\ \protect \BOthers {.}}{%
Kungurtsev%
, Peng%
\BCBL {}\ \protect \BOthers {.}}{%
{\protect \APACyear {2024}}%
}]{%
kungurtsev2024distillation}
\APACinsertmetastar {%
kungurtsev2024distillation}%
\begin{APACrefauthors}%
Kungurtsev, V.%
, Peng, Y.%
, Gu, J.%
, Vahidian, S.%
, Quinn, A.%
, Idlahcen, F.%
\BCBL {} Chen, Y.%
\end{APACrefauthors}%
\unskip\
\newblock
\APACrefYearMonthDay{2024}{}{}.
\newblock
\APACrefbtitle {Dataset Distillation from First Principles: Integrating Core
  Information Extraction and Purposeful Learning.} {Dataset distillation from
  first principles: Integrating core information extraction and purposeful
  learning.}
\newblock
\APACrefnote{arXiv:2409.01410}
\PrintBackRefs{\CurrentBib}

\bibitem [\protect \citeauthoryear {%
Lu%
\ \protect \BOthers {.}}{%
Lu%
\ \protect \BOthers {.}}{%
{\protect \APACyear {2026}}%
}]{%
lu2026}
\APACinsertmetastar {%
lu2026}%
\begin{APACrefauthors}%
Lu, B.%
, Hill, M.%
, Dagbasi, A.%
, Fernandez-Carri{\'o}n, R.%
, Rossiou, D.%
, Harrington, E.%
\BDBL {}{CoDiet Consortium}%
\end{APACrefauthors}%
\unskip\
\newblock
\APACrefYearMonthDay{2026}{}{}.
\newblock
{\BBOQ}\APACrefatitle {Use of an {AI}-driven personalised dietary advice or a
  general dietary advice to improve dietary intake in a population at risk of
  cardiovascular disease} {Use of an {AI}-driven personalised dietary advice or
  a general dietary advice to improve dietary intake in a population at risk of
  cardiovascular disease}.{\BBCQ}
\newblock
\APACjournalVolNumPages{F1000Research}{15}{}{2037,}
\newblock
\begin{APACrefDOI} \doi{10.12688/f1000research.192145.1} \end{APACrefDOI}
\newblock
\APACrefnote{Study protocol, 9 December}
\newblock

\newblock

\PrintBackRefs{\CurrentBib}

\bibitem [\protect \citeauthoryear {%
Mannor%
, Kozdoba%
\BCBL {}\ \BBA {} Perets%
}{%
Mannor%
\ \protect \BOthers {.}}{%
{\protect \APACyear {2024}}%
}]{%
d43}
\APACinsertmetastar {%
d43}%
\begin{APACrefauthors}%
Mannor, S.%
, Kozdoba, M.%
\BCBL {} Perets, B.%
\end{APACrefauthors}%
\unskip\
\newblock
\APACrefYearMonthDay{2024}{}{}.
\newblock
\APACrefbtitle {{D4.3} A preliminary report on personalised nutrition via
  reinforcement learning} {{D4.3} a preliminary report on personalised
  nutrition via reinforcement learning}\ \APACbVolEdTR{}{\BTR{}}.
\newblock
\APACaddressInstitution{}{CoDiet, Horizon Europe grant 101084642}.
\newblock
\begin{APACrefURL}
  {https://ec.europa.eu/research/participants/documents/downloadPublic?appId=PPGMS&documentIds=080166e516ad15b8}
  \end{APACrefURL}
\newblock
\APACrefnote{Version 1.0, 31 December 2024. {Ares}(2024)9266929}
\PrintBackRefs{\CurrentBib}

\bibitem [\protect \citeauthoryear {%
Marecek%
\ \BBA {} {CoDiet Consortium}%
}{%
Marecek%
\ \BBA {} {CoDiet Consortium}%
}{%
{\protect \APACyear {2023}}%
}]{%
codiet_d32}
\APACinsertmetastar {%
codiet_d32}%
\begin{APACrefauthors}%
Marecek, J.%
\BCBT {}\ \BBA {} {CoDiet Consortium}.%
\end{APACrefauthors}%
\unskip\
\newblock
\APACrefYearMonthDay{2023}{}{}.
\newblock
\APACrefbtitle {D3.2 A Prototype in Causal Discovery} {D3.2 a prototype in
  causal discovery}\ \APACbVolEdTR{}{\BTR{}}.
\newblock
\APACaddressInstitution{}{CoDiet, Horizon Europe Grant 101084642}.
\newblock
\begin{APACrefURL}
  {https://www.codiet.eu/wp-content/uploads/2024/11/D3.2-A-Prototype-in-Causal-Discovery_CoDiet.pdf}
  \end{APACrefURL}
\newblock
\APACrefnote{Version 1.0, delivery 31 December 2023}
\PrintBackRefs{\CurrentBib}

\bibitem [\protect \citeauthoryear {%
Nodelman%
, Shelton%
\BCBL {}\ \BBA {} Koller%
}{%
Nodelman%
\ \protect \BOthers {.}}{%
{\protect \APACyear {2002}}%
}]{%
nodelman2002ctbn}
\APACinsertmetastar {%
nodelman2002ctbn}%
\begin{APACrefauthors}%
Nodelman, U.%
, Shelton, C.R.%
\BCBL {} Koller, D.%
\end{APACrefauthors}%
\unskip\
\newblock
\APACrefYearMonthDay{2002}{}{}.
\newblock
{\BBOQ}\APACrefatitle {Continuous Time {Bayesian} Networks} {Continuous time
  {Bayesian} networks}.{\BBCQ}
\newblock
 \APACrefbtitle {Proceedings of the 18th Conference on Uncertainty in
  Artificial Intelligence.} {Proceedings of the 18th conference on uncertainty
  in artificial intelligence.}
\newblock
\begin{APACrefURL} {https://ai.stanford.edu/~nodelman/papers/ctbn.html}
  \end{APACrefURL}
\PrintBackRefs{\CurrentBib}

\bibitem [\protect \citeauthoryear {%
Osband%
, Russo%
\BCBL {}\ \BBA {} {Van Roy}%
}{%
Osband%
\ \protect \BOthers {.}}{%
{\protect \APACyear {2013}}%
}]{%
osband2013posterior}
\APACinsertmetastar {%
osband2013posterior}%
\begin{APACrefauthors}%
Osband, I.%
, Russo, D.%
\BCBL {} {Van Roy}, B.%
\end{APACrefauthors}%
\unskip\
\newblock
\APACrefYearMonthDay{2013}{}{}.
\newblock
{\BBOQ}\APACrefatitle {(More) Efficient Reinforcement Learning via Posterior
  Sampling} {(more) efficient reinforcement learning via posterior
  sampling}.{\BBCQ}
\newblock
 \APACrefbtitle {Advances in Neural Information Processing Systems} {Advances
  in neural information processing systems}\ (\BVOL~26).
\newblock
\begin{APACrefURL}
  {https://proceedings.neurips.cc/paper/2013/hash/6a5889bb0190d0211a991f47bb19a777-Abstract.html}
  \end{APACrefURL}
\PrintBackRefs{\CurrentBib}

\bibitem [\protect \citeauthoryear {%
Pearl%
}{%
Pearl%
}{%
{\protect \APACyear {2009}}%
}]{%
pearl2009causality}
\APACinsertmetastar {%
pearl2009causality}%
\begin{APACrefauthors}%
Pearl, J.%
\end{APACrefauthors}%
\unskip\
\newblock
\APACrefYear{2009}.
\newblock
\APACrefbtitle {Causality: Models, Reasoning, and Inference} {Causality:
  Models, reasoning, and inference}\ (\PrintOrdinal{2}\ \BEd).
\newblock
\APACaddressPublisher{}{Cambridge University Press}.
\PrintBackRefs{\CurrentBib}

\bibitem [\protect \citeauthoryear {%
Peters%
, Mooij%
, Janzing%
\BCBL {}\ \BBA {} Sch{\"o}lkopf%
}{%
Peters%
\ \protect \BOthers {.}}{%
{\protect \APACyear {2014}}%
}]{%
peters2014additive}
\APACinsertmetastar {%
peters2014additive}%
\begin{APACrefauthors}%
Peters, J.%
, Mooij, J.M.%
, Janzing, D.%
\BCBL {} Sch{\"o}lkopf, B.%
\end{APACrefauthors}%
\unskip\
\newblock
\APACrefYearMonthDay{2014}{}{}.
\newblock
{\BBOQ}\APACrefatitle {Causal Discovery with Continuous Additive Noise Models}
  {Causal discovery with continuous additive noise models}.{\BBCQ}
\newblock
\APACjournalVolNumPages{Journal of Machine Learning
  Research}{15}{}{2009--2053,}
\newblock
\begin{APACrefURL} {https://jmlr.org/papers/v15/peters14a.html}
  \end{APACrefURL}
\newblock

\newblock

\PrintBackRefs{\CurrentBib}

\bibitem [\protect \citeauthoryear {%
Prentice%
}{%
Prentice%
}{%
{\protect \APACyear {1989}}%
}]{%
prentice1989surrogate}
\APACinsertmetastar {%
prentice1989surrogate}%
\begin{APACrefauthors}%
Prentice, R.L.%
\end{APACrefauthors}%
\unskip\
\newblock
\APACrefYearMonthDay{1989}{}{}.
\newblock
{\BBOQ}\APACrefatitle {Surrogate Endpoints in Clinical Trials: Definition and
  Operational Criteria} {Surrogate endpoints in clinical trials: Definition and
  operational criteria}.{\BBCQ}
\newblock
\APACjournalVolNumPages{Statistics in Medicine}{8}{4}{431--440,}
\newblock
\begin{APACrefDOI} \doi{10.1002/sim.4780080407} \end{APACrefDOI}
\newblock

\newblock

\PrintBackRefs{\CurrentBib}

\bibitem [\protect \citeauthoryear {%
Rashidinejad%
, Zhu%
, Ma%
, Jiao%
\BCBL {}\ \BBA {} Russell%
}{%
Rashidinejad%
\ \protect \BOthers {.}}{%
{\protect \APACyear {2021}}%
}]{%
rashidinejad2021pessimism}
\APACinsertmetastar {%
rashidinejad2021pessimism}%
\begin{APACrefauthors}%
Rashidinejad, P.%
, Zhu, B.%
, Ma, C.%
, Jiao, J.%
\BCBL {} Russell, S.J.%
\end{APACrefauthors}%
\unskip\
\newblock
\APACrefYearMonthDay{2021}{}{}.
\newblock
{\BBOQ}\APACrefatitle {Bridging Offline Reinforcement Learning and Imitation
  Learning: A Tale of Pessimism} {Bridging offline reinforcement learning and
  imitation learning: A tale of pessimism}.{\BBCQ}
\newblock
 \APACrefbtitle {Advances in Neural Information Processing Systems} {Advances
  in neural information processing systems}\ (\BVOL~34).
\newblock
\begin{APACrefURL}
  {https://papers.neurips.cc/paper_files/paper/2021/hash/60ce36723c17bbac504f2ef4c8a46995-Abstract.html}
  \end{APACrefURL}
\PrintBackRefs{\CurrentBib}

\bibitem [\protect \citeauthoryear {%
Ryt{\'i}{\v r}%
, Wodecki%
, Korpas%
\BCBL {}\ \BBA {} Mare{\v c}ek%
}{%
Ryt{\'i}{\v r}%
, Wodecki%
, Korpas%
\BCBL {}\ \BBA {} Mare{\v c}ek%
}{%
{\protect \APACyear {2025}}%
}]{%
rytir2024exdbn}
\APACinsertmetastar {%
rytir2024exdbn}%
\begin{APACrefauthors}%
Ryt{\'i}{\v r}, P.%
, Wodecki, A.%
, Korpas, G.%
\BCBL {} Mare{\v c}ek, J.%
\end{APACrefauthors}%
\unskip\
\newblock
\APACrefYearMonthDay{2025}{}{}.
\newblock
{\BBOQ}\APACrefatitle {{ExDBN}: Learning Dynamic {Bayesian} Networks Using
  Extended Mixed-Integer Programming Formulations} {{ExDBN}: Learning dynamic
  {Bayesian} networks using extended mixed-integer programming
  formulations}.{\BBCQ}
\newblock
\APACjournalVolNumPages{Transactions on Machine Learning Research}{}{}{,}
\newblock
\begin{APACrefURL} {https://arxiv.org/abs/2410.16100v3} \end{APACrefURL}
\newblock
\APACrefnote{arXiv:2410.16100, version 3, November 2025}
\newblock

\newblock

\PrintBackRefs{\CurrentBib}

\bibitem [\protect \citeauthoryear {%
Ryt{\'i}{\v r}%
, Wodecki%
\BCBL {}\ \BBA {} Mare{\v c}ek%
}{%
Ryt{\'i}{\v r}%
, Wodecki%
\BCBL {}\ \BBA {} Mare{\v c}ek%
}{%
{\protect \APACyear {2025}}%
}]{%
rytir2024exdag}
\APACinsertmetastar {%
rytir2024exdag}%
\begin{APACrefauthors}%
Ryt{\'i}{\v r}, P.%
, Wodecki, A.%
\BCBL {} Mare{\v c}ek, J.%
\end{APACrefauthors}%
\unskip\
\newblock
\APACrefYearMonthDay{2025}{}{}.
\newblock
\APACrefbtitle {{ExDAG}: An {MIQP} Formulation and Algorithm for Learning
  {DAGs}.} {{ExDAG}: An {MIQP} formulation and algorithm for learning {DAGs}.}
\newblock
\APACrefnote{arXiv:2406.15229v2, posted 19 November 2025, first version 21 June
  2024}
\PrintBackRefs{\CurrentBib}

\bibitem [\protect \citeauthoryear {%
Shimizu%
, Hoyer%
, Hyv{\"a}rinen%
\BCBL {}\ \BBA {} Kerminen%
}{%
Shimizu%
\ \protect \BOthers {.}}{%
{\protect \APACyear {2006}}%
}]{%
shimizu2006lingam}
\APACinsertmetastar {%
shimizu2006lingam}%
\begin{APACrefauthors}%
Shimizu, S.%
, Hoyer, P.O.%
, Hyv{\"a}rinen, A.%
\BCBL {} Kerminen, A.%
\end{APACrefauthors}%
\unskip\
\newblock
\APACrefYearMonthDay{2006}{}{}.
\newblock
{\BBOQ}\APACrefatitle {A Linear Non-{Gaussian} Acyclic Model for Causal
  Discovery} {A linear non-{Gaussian} acyclic model for causal
  discovery}.{\BBCQ}
\newblock
\APACjournalVolNumPages{Journal of Machine Learning Research}{7}{}{2003--2030,}
\newblock
\begin{APACrefURL} {https://jmlr.org/papers/v7/shimizu06a.html}
  \end{APACrefURL}
\newblock

\newblock

\PrintBackRefs{\CurrentBib}

\bibitem [\protect \citeauthoryear {%
Silander%
\ \BBA {} Myllym{\"a}ki%
}{%
Silander%
\ \BBA {} Myllym{\"a}ki%
}{%
{\protect \APACyear {2006}}%
}]{%
silander2006exact}
\APACinsertmetastar {%
silander2006exact}%
\begin{APACrefauthors}%
Silander, T.%
\BCBT {}\ \BBA {} Myllym{\"a}ki, P.%
\end{APACrefauthors}%
\unskip\
\newblock
\APACrefYearMonthDay{2006}{}{}.
\newblock
{\BBOQ}\APACrefatitle {A Simple Approach for Finding the Globally Optimal
  {Bayesian} Network Structure} {A simple approach for finding the globally
  optimal {Bayesian} network structure}.{\BBCQ}
\newblock
 \APACrefbtitle {Proceedings of the Twenty-Second Conference on Uncertainty in
  Artificial Intelligence} {Proceedings of the twenty-second conference on
  uncertainty in artificial intelligence}\ (\BPGS\ 445--452).
\newblock
\begin{APACrefURL} {https://arxiv.org/abs/1206.6875} \end{APACrefURL}
\PrintBackRefs{\CurrentBib}

\bibitem [\protect \citeauthoryear {%
Voelkle%
\ \BBA {} Oud%
}{%
Voelkle%
\ \BBA {} Oud%
}{%
{\protect \APACyear {2013}}%
}]{%
voelkle2013irregular}
\APACinsertmetastar {%
voelkle2013irregular}%
\begin{APACrefauthors}%
Voelkle, M.C.%
\BCBT {}\ \BBA {} Oud, J.H.L.%
\end{APACrefauthors}%
\unskip\
\newblock
\APACrefYearMonthDay{2013}{}{}.
\newblock
{\BBOQ}\APACrefatitle {Continuous Time Modelling with Individually Varying Time
  Intervals for Oscillating and Non-Oscillating Processes} {Continuous time
  modelling with individually varying time intervals for oscillating and
  non-oscillating processes}.{\BBCQ}
\newblock
\APACjournalVolNumPages{British Journal of Mathematical and Statistical
  Psychology}{66}{1}{103--126,}
\newblock
\begin{APACrefDOI} \doi{10.1111/j.2044-8317.2012.02043.x} \end{APACrefDOI}
\newblock

\newblock

\PrintBackRefs{\CurrentBib}

\bibitem [\protect \citeauthoryear {%
Voelkle%
, Oud%
, Davidov%
\BCBL {}\ \BBA {} Schmidt%
}{%
Voelkle%
\ \protect \BOthers {.}}{%
{\protect \APACyear {2012}}%
}]{%
voelkle2012continuous}
\APACinsertmetastar {%
voelkle2012continuous}%
\begin{APACrefauthors}%
Voelkle, M.C.%
, Oud, J.H.L.%
, Davidov, E.%
\BCBL {} Schmidt, P.%
\end{APACrefauthors}%
\unskip\
\newblock
\APACrefYearMonthDay{2012}{}{}.
\newblock
{\BBOQ}\APACrefatitle {An {SEM} Approach to Continuous Time Modeling of Panel
  Data: Relating Authoritarianism and Anomia} {An {SEM} approach to continuous
  time modeling of panel data: Relating authoritarianism and anomia}.{\BBCQ}
\newblock
\APACjournalVolNumPages{Psychological Methods}{17}{2}{176--192,}
\newblock
\begin{APACrefDOI} \doi{10.1037/a0027543} \end{APACrefDOI}
\newblock

\newblock

\PrintBackRefs{\CurrentBib}

\bibitem [\protect \citeauthoryear {%
Wainwright%
}{%
Wainwright%
}{%
{\protect \APACyear {2009}}%
}]{%
wainwright2009limits}
\APACinsertmetastar {%
wainwright2009limits}%
\begin{APACrefauthors}%
Wainwright, M.J.%
\end{APACrefauthors}%
\unskip\
\newblock
\APACrefYearMonthDay{2009}{}{}.
\newblock
{\BBOQ}\APACrefatitle {Information-Theoretic Limits on Sparsity Recovery in the
  High-Dimensional and Noisy Setting} {Information-theoretic limits on sparsity
  recovery in the high-dimensional and noisy setting}.{\BBCQ}
\newblock
\APACjournalVolNumPages{IEEE Transactions on Information
  Theory}{55}{12}{5728--5741,}
\newblock
\begin{APACrefDOI} \doi{10.1109/TIT.2009.2032816} \end{APACrefDOI}
\newblock

\newblock

\PrintBackRefs{\CurrentBib}

\bibitem [\protect \citeauthoryear {%
Werhli%
\ \BBA {} Husmeier%
}{%
Werhli%
\ \BBA {} Husmeier%
}{%
{\protect \APACyear {2007}}%
}]{%
werhli2007prior}
\APACinsertmetastar {%
werhli2007prior}%
\begin{APACrefauthors}%
Werhli, A.V.%
\BCBT {}\ \BBA {} Husmeier, D.%
\end{APACrefauthors}%
\unskip\
\newblock
\APACrefYearMonthDay{2007}{}{}.
\newblock
{\BBOQ}\APACrefatitle {Reconstructing gene regulatory networks with {Bayesian}
  networks by combining expression data with multiple sources of prior
  knowledge} {Reconstructing gene regulatory networks with {Bayesian} networks
  by combining expression data with multiple sources of prior
  knowledge}.{\BBCQ}
\newblock
\APACjournalVolNumPages{Statistical Applications in Genetics and Molecular
  Biology}{6}{1}{Article 15,}
\newblock
\begin{APACrefDOI} \doi{10.2202/1544-6115.1282} \end{APACrefDOI}
\newblock

\newblock

\PrintBackRefs{\CurrentBib}

\bibitem [\protect \citeauthoryear {%
Wu%
, Li%
, Kuang%
, Zhang%
\BCBL {}\ \BBA {} Wu%
}{%
Wu%
\ \protect \BOthers {.}}{%
{\protect \APACyear {2024}}%
}]{%
wu2024twoslices}
\APACinsertmetastar {%
wu2024twoslices}%
\begin{APACrefauthors}%
Wu, A.%
, Li, H.%
, Kuang, K.%
, Zhang, K.%
\BCBL {} Wu, F.%
\end{APACrefauthors}%
\unskip\
\newblock
\APACrefYearMonthDay{2024}{}{}.
\newblock
{\BBOQ}\APACrefatitle {Learning Causal Relations from Subsampled Time Series
  with Two Time-Slices} {Learning causal relations from subsampled time series
  with two time-slices}.{\BBCQ}
\newblock
 \APACrefbtitle {Proceedings of the 41st International Conference on Machine
  Learning} {Proceedings of the 41st international conference on machine
  learning}\ (\BVOL~235, \BPGS\ 53635--53655).
\newblock
\begin{APACrefURL} {https://proceedings.mlr.press/v235/wu24p.html}
  \end{APACrefURL}
\PrintBackRefs{\CurrentBib}

\bibitem [\protect \citeauthoryear {%
Yao%
, M{\"u}ller%
\BCBL {}\ \BBA {} Wang%
}{%
Yao%
\ \protect \BOthers {.}}{%
{\protect \APACyear {2005}}%
}]{%
yao2005sparse}
\APACinsertmetastar {%
yao2005sparse}%
\begin{APACrefauthors}%
Yao, F.%
, M{\"u}ller, H\BHBI G.%
\BCBL {} Wang, J\BHBI L.%
\end{APACrefauthors}%
\unskip\
\newblock
\APACrefYearMonthDay{2005}{}{}.
\newblock
{\BBOQ}\APACrefatitle {Functional data analysis for sparse longitudinal data}
  {Functional data analysis for sparse longitudinal data}.{\BBCQ}
\newblock
\APACjournalVolNumPages{Journal of the American Statistical
  Association}{100}{470}{577--590,}
\newblock
\begin{APACrefDOI} \doi{10.1198/016214504000001745} \end{APACrefDOI}
\newblock

\newblock

\PrintBackRefs{\CurrentBib}

\bibitem [\protect \citeauthoryear {%
Young%
, Raftery%
\BCBL {}\ \BBA {} Yeung%
}{%
Young%
\ \protect \BOthers {.}}{%
{\protect \APACyear {2014}}%
}]{%
young2014scanbma}
\APACinsertmetastar {%
young2014scanbma}%
\begin{APACrefauthors}%
Young, W.C.%
, Raftery, A.E.%
\BCBL {} Yeung, K.Y.%
\end{APACrefauthors}%
\unskip\
\newblock
\APACrefYearMonthDay{2014}{}{}.
\newblock
{\BBOQ}\APACrefatitle {Fast {Bayesian} inference for gene regulatory networks
  using {ScanBMA}} {Fast {Bayesian} inference for gene regulatory networks
  using {ScanBMA}}.{\BBCQ}
\newblock
\APACjournalVolNumPages{BMC Systems Biology}{8}{}{47,}
\newblock
\begin{APACrefDOI} \doi{10.1186/1752-0509-8-47} \end{APACrefDOI}
\newblock

\newblock

\PrintBackRefs{\CurrentBib}

\end{thebibliography}
\end{document}